%% file: main.tex
\documentclass[10pt,twocolumn,letterpaper]{article}

\input{preamble}
\usepackage{balance}
\usepackage[letterpaper,left=1in,right=1in,top=.90in,bottom=.90in,includefoot,footskip=20pt,headheight=0pt,headsep=0pt]{geometry}
\definecolor{linkblue}{rgb}{0.21,0.49,0.74}
\usepackage[pagebackref,breaklinks,colorlinks,allcolors=linkblue,unicode]{hyperref}
\hypersetup{pdftitle={DirectAct: Action Experts Can Just Predict the Action Chunk without Denoising},pdfauthor={Yuanhao Guo, Junhao Tan, Hejun Zhang, Boxuan Dong, Bin Xiao, Junyi Hu, Zhenxiong Tan, Weihao Yu}}
\title{DirectAct: Action Experts Can Just Predict the Action Chunk without Denoising}
\author{%
\fontsize{12}{15}\selectfont
Yuanhao Guo\textsuperscript{1}, Junhao Tan\textsuperscript{1}, Hejun Zhang\textsuperscript{1}, Boxuan Dong\textsuperscript{1}\\[2pt]
Bin Xiao\textsuperscript{1}, Junyi Hu\textsuperscript{2}, Zhenxiong Tan\textsuperscript{3}, Weihao Yu\textsuperscript{1}\\[5pt]
\fontsize{10.5}{13}\selectfont
\textsuperscript{1}Peking University\hspace{1em}\textsuperscript{2}Southern University of Science and Technology\hspace{1em}\textsuperscript{3}National University of Singapore
}
\makeatletter
\newcommand{\DirectActRepo}{github.com/iPPLab/DirectAct}
\newcommand{\CodeLink}{\textbf{Code:}~\href{https://\DirectActRepo}{\DirectActRepo}}
\def\@maketitle{%
  \begingroup\centering
  {\fontsize{13.4}{16}\selectfont\bfseries\@title\par}%
  \vspace{10pt}%
  {\normalsize\@author\par}%
  \vspace{4pt}%
  {\normalsize\CodeLink\par}%
  \vspace{10pt}%
  \endgroup
  \input{sec/overview}  \par\vspace{14pt}%
}
\makeatother
\begin{document}
\raggedbottom
\linespread{1.00}\selectfont
\maketitle
\makeatletter
\patchcmd{\@BAlancecol}{\setbox\@leftcolumn}{\advance\@tempdima by 3pt\setbox\@leftcolumn}{}{}
\makeatother
\balance
\pdfbookmark[1]{Abstract}{abstract}
\begingroup
\linespread{1.06}\selectfont\hyphenpenalty=8000\emergencystretch=1em\relax\input{sec/0_abstract}
\endgroup
\clearpage\nobalance
\flushbottom
\setlength{\parskip}{0pt plus .7pt}
\input{sec/1_intro}
\input{sec/models_figure}
\input{sec/2_related_work}
\input{sec/3_method}
\input{sec/4_experiments}
\setlength{\parskip}{0pt}
\clubpenalty=150\widowpenalty=150
\par\penalty-10000
\input{sec/5_discussion}
\linespread{.978}\selectfont
\begingroup
\input{sec/6_conclusion}
\par\endgroup
\par\penalty-10000
\linespread{1.00}\selectfont
\pdfbookmark[1]{LLM usage statement}{llmstatement}\section*{LLM usage statement}
The authors led the formulation of the research problem, experimental design, and final research decisions. OpenAI Codex assisted with research-plan discussions, literature search and comparison, citation organization, code implementation and debugging, experiment execution, result organization and analysis, text editing, figure creation and layout, and drafting and organizing the manuscript. Devin was used to polish the manuscript. The authors personally read and verified the cited literature, reviewed and revised tool-generated content, and take full responsibility for experimental validation and the accuracy, originality, and integrity of the submitted work.
\pdfbookmark[1]{Acknowledgments}{thanks}\section*{Acknowledgments}
This research was supported in part with Cloud TPUs from Google's TPU Research Cloud (TRC).

{\linespread{1.00}\selectfont\small
\setlength{\bibsep}{5pt plus 2pt minus .5pt}\fontsize{9.2}{11.5}\selectfont\setlength{\emergencystretch}{1em}
\pdfbookmark[1]{References}{references}
\bibliographystyle{plainnat}
\setlength{\labelsep}{3.4pt}

\pretocmd{\bibitem}{%
  \ifnum\value{page}=\getpagerefnumber{bibend}\relax
    \balance
    \setlength{\itemsep}{5pt}
    \tolerance=1500\hyphenpenalty=500
  \fi
}{}{}
\bibliography{main}\label{bibend}
\par
}
\clearpage\nobalance
\captionsetup[figure]{skip=3pt}
\captionsetup[table]{position=top,skip=3pt}
\setlength{\textfloatsep}{10pt plus 2pt minus 2pt}
\setlength{\dbltextfloatsep}{10pt plus 2pt minus 2pt}
\linespread{1}\selectfont
\raggedbottom\appendix
\newgeometry{left=1in,right=1in,top=.85in,bottom=.85in,includefoot,footskip=20pt,headheight=0pt,headsep=0pt}
\onecolumn
\input{sec/A_implementation}
\input{sec/B_results}
\input{sec/C_analysis}
\input{sec/D_real_world}
\end{document}

%% file: sec/overview.tex
\begin{minipage}{\textwidth}
\centering
\captionsetup[figure]{skip=6pt}
\includegraphics[trim=6bp 0bp 20bp 0bp,width=\textwidth]{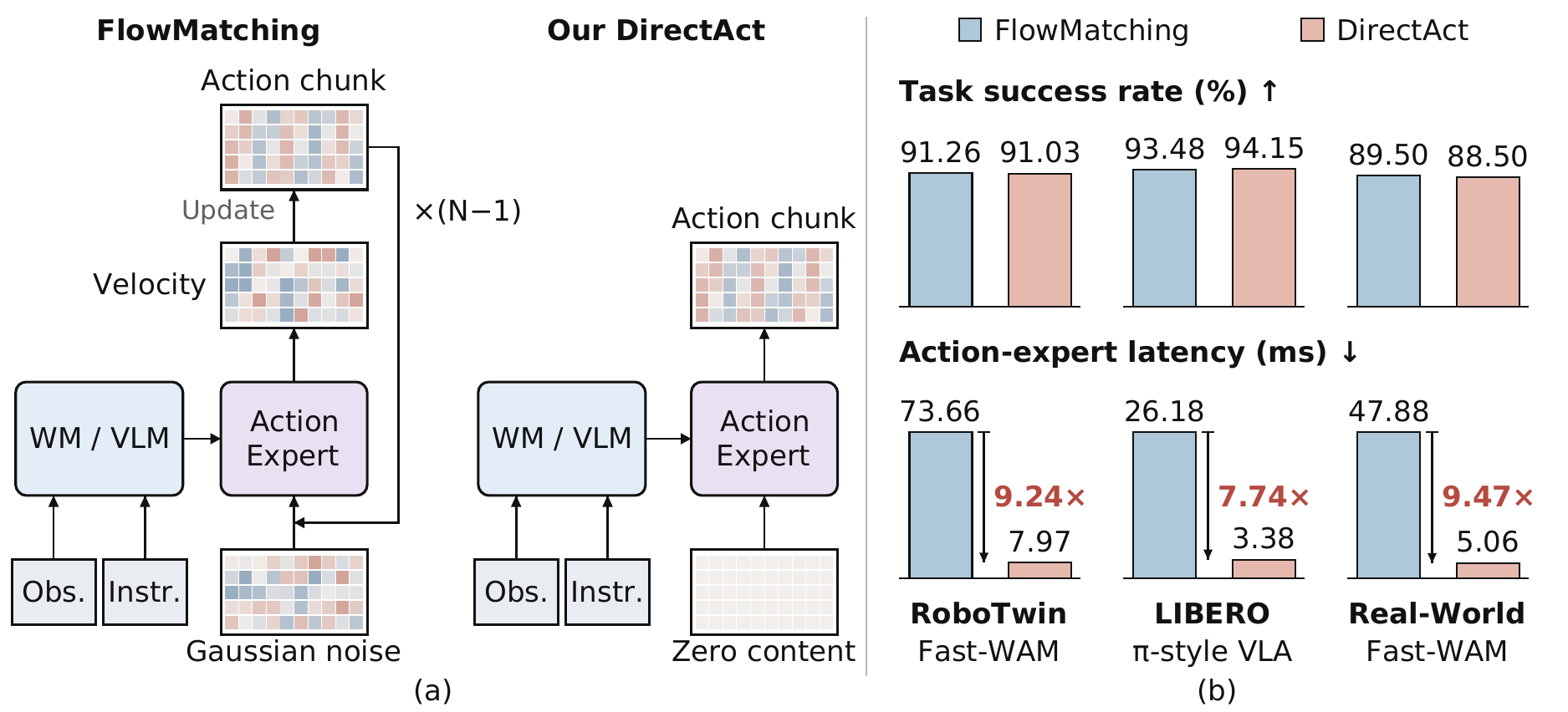}
\captionof{figure}{\textbf{Overview of DirectAct.} (a) DirectAct preserves the architecture of the conditioning backbone and action expert. It predicts the full action chunk from fixed zero content embeddings without sampling noise or integrating velocities. $N$ denotes the number of action expert calls per chunk. (b) On RoboTwin, LIBERO, and four real-world tasks, DirectAct trained with the Huber loss achieves success rates comparable to those of ten-step flow matching while speeding up the action expert by $7.74$--$9.47\times$. The top row shows task success rates and the bottom row shows action expert latency.}
\label{fig:overview}
\end{minipage}

%% file: sec/0_abstract.tex
\begin{abstract}
Flow-matching action experts in world action models (WAMs) and vision-language-action models (VLAs) typically generate action chunks through iterative denoising. Can direct prediction reduce computation while preserving control performance? We introduce DirectAct, a deterministic approach that preserves the architecture of both the conditioning backbone and the action expert. We set the projected action content embeddings to zero and directly supervise the full action chunk using robot demonstrations. DirectAct requires a single forward pass, with no noise sampling, velocity integration, or teacher distillation. We compare action generation methods in two Mixture-of-Transformers (MoT) models, Fast-WAM and a $\pi$-style VLA based on $\pi_{0.5}$. We match training data and budgets within each setting and retain the video prediction objective in Fast-WAM. On Fast-WAM/RoboTwin, both one-step integration of conventional flow matching and MeanFlow trail the ten-step baseline by over 12 percentage points in mean success rate, whereas DirectAct falls short by less than 0.25 points. On $\pi$-style VLA/LIBERO, DirectAct trails the best method by just 0.5 percentage points. With Fast-WAM, DirectAct and ten-step flow matching achieve similar mean success rates across four real-world Franka tasks. On RoboTwin, DirectAct also reaches high closed-loop success rates earlier in training than the ten-step baseline. In controlled multi-route tests, DirectAct achieves comparable or higher closed-loop success than ten-step flow matching when each scene has one demonstrated route. Relative to ten-step flow matching, DirectAct speeds up the action expert by $7.74$--$9.47\times$ and the full policy by $1.19$--$1.98\times$ at a similar cost per training update. In both architectures, direct prediction combines strong control performance with efficient learning and inference without iterative denoising.
\end{abstract}

%% file: sec/1_intro.tex
\section{Introduction}
\label{sec:introduction}

World action models (WAMs) and vision-language-action models (VLAs) map visual observations and language instructions to continuous robot actions~\cite{rt1,rt2,octo,openvla,uwm}. In recent models such as Fast-WAM, $\pi_0$, and $\pi_{0.5}$~\cite{fastwamv2,pi0,pi05}, a conditioning backbone encodes the scene and the task, while a separately parameterized action expert uses flow matching~\cite{lipman2023flow,rectifiedflow} to generate a chunk of future actions~\cite{act}. At inference, a numerical solver starts from random noise and iteratively integrates the velocity field predicted by the expert. Even when the policy reuses cached conditioning features across integration steps, it must evaluate the expert repeatedly each time the robot replans. Do these action experts need iterative denoising to achieve strong control performance?

Prior work has reduced the cost of action generation by taking fewer integration steps~\cite{whenone,letsimple}, learning the average velocity over a time interval~\cite{geng2025meanflow}, or distilling a teacher policy~\cite{consistencypolicy,onedp,onestepwam}. OpenVLA-OFT~\cite{oft} and Light-WAM~\cite{lightwam} have also shown the potential of direct action regression for robot control. These studies differ in their conditioning backbones, action decoders, supervision, and training data, making it difficult to isolate how much iterative generation contributes to control performance. A further question arises in manipulation tasks that admit several valid routes. When experts take different routes to accomplish the same task, how reliably can a deterministic policy control the robot in closed loop? How does its performance depend on the distribution of those routes in the demonstrations?

We propose \textbf{DirectAct}, a deterministic approach to action generation that uses the existing action expert. As shown in \figref[(a)]{fig:overview}, we fix the action content embeddings at zero and change the prediction target from the velocity along a generative path to the demonstrated action chunk itself. The expert then predicts the entire chunk from the current observation and instruction in a single forward pass. We compare FlowMatching, DirectAct, MeanFlow, and Endpoint FM in two Mixture-of-Transformers (MoT) models~\cite{mot}, Fast-WAM and a $\pi$-style VLA based on the $\pi_{0.5}$ architecture. Endpoint FM is a one-step flow-matching model trained at the noise endpoint. It can also be viewed as noise-conditioned residual action regression, making it a useful comparison for examining the role of input noise. Within each setting, we hold the training data, initialization of shared components, and training budget fixed across methods. All Fast-WAM variants retain the video prediction objective.

The relative performance of methods that use a single forward pass varies across settings. MeanFlow achieves the highest success rate on LIBERO~\cite{libero2023}. On RoboTwin~\cite{robotwin2025}, however, it performs similarly to conventional flow matching with a single integration step. Both trail the ten-step baseline by more than 12 percentage points. DirectAct comes close to the best result on both benchmarks. On RoboTwin, it achieves a mean success rate of 91.03\% compared with 91.26\% for ten-step flow matching and reaches higher closed-loop success rates early in training. The two methods also achieve similar mean success rates across four real-world manipulation tasks on a Franka robot. DirectAct reduces the cost of action generation in all three settings (\figref[(b)]{fig:overview}), while training time per update remains close to that of conventional flow matching (\tabref{tab:efficiency}).

To study how deterministic prediction fares with multiple valid routes, we construct controlled training sets for five RoboTwin tasks. We vary both the proportion of demonstrations that follow each route and the assignment of routes to scenes. When only one route is demonstrated per scene, DirectAct achieves a closed-loop success rate comparable to or higher than that of ten-step flow matching. When demonstrations follow different routes from the same observation, providing the first actions from an expert can narrow the gap between the two methods. DirectAct remains competitive during subsequent closed-loop execution.

Our contributions are threefold.
\begin{itemize}
\item DirectAct enables existing WAM and VLA action experts to predict an entire action chunk in a single forward pass without iterative denoising or teacher distillation.
\item Across two MoT architectures, two simulation benchmarks, and four real-world tasks, DirectAct achieves control performance comparable to that of multi-step flow matching at lower inference cost. It also converges faster on RoboTwin.
\item Controlled experiments with multi-route demonstrations reveal how the distribution of expert routes affects deterministic action prediction. Interventions on the initial actions probe how these actions influence subsequent closed-loop execution.
\end{itemize}

%% file: sec/models_figure.tex
\begin{figure*}[t]
  \centering
  \includegraphics[width=\textwidth]{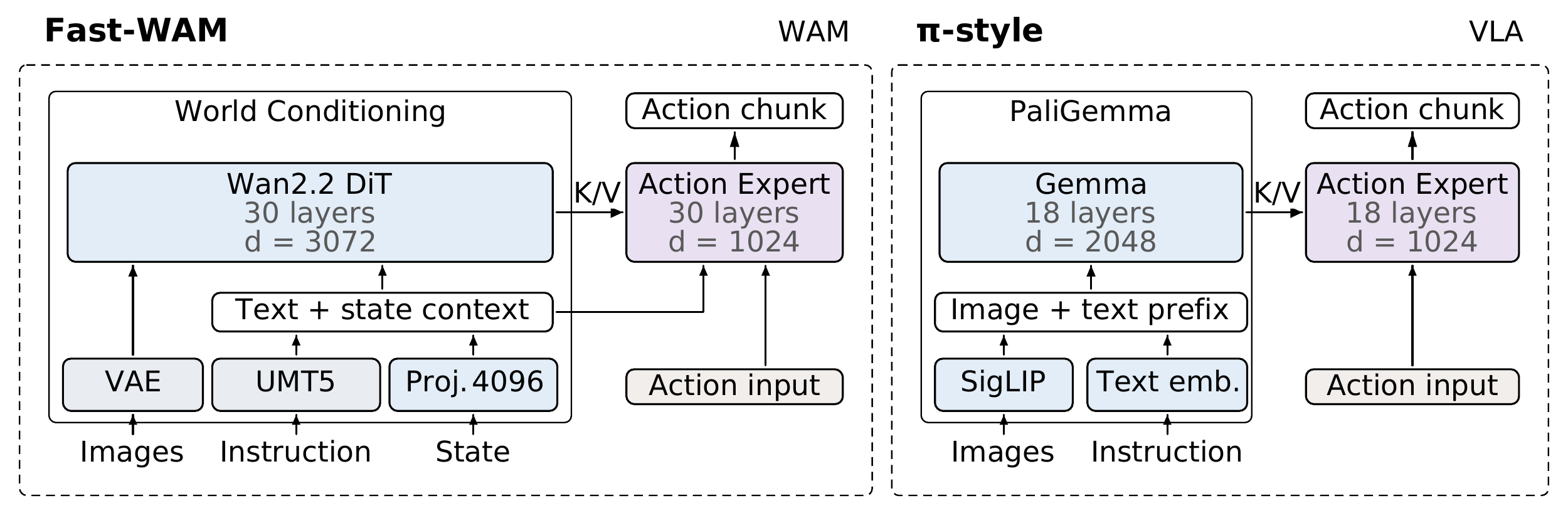}
\caption{\textbf{Fast-WAM (left) and the $\pi$-style VLA (right).} All four action generation methods preserve the architecture of the conditioning backbone and the action expert. K/V denotes attention keys and values, and $d$ denotes the hidden dimension.}
  \label{fig:models}

\end{figure*}

%% file: sec/2_related_work.tex
\section{Related work}
\label{sec:related}

\paperparagraph{Action generation in VLAs and WAMs.}
Policies can represent multiple valid actions for the same observation using energy-based models~\cite{ibc} or discrete action bins with continuous offsets~\cite{bet}. Diffusion Policy~\cite{diffusionpolicy} models action sequences through conditional diffusion and generates continuous action chunks by iterative denoising. Both $\pi_0$~\cite{pi0} and $\pi_{0.5}$~\cite{pi05} pair a pretrained vision-language model with a flow-matching action expert. Other approaches to robot control use video planning, predictive representations, or joint modeling of video and actions~\cite{unipi,gr1,vpp,uva,uwm}. Fast-WAM~\cite{fastwamv2} learns video prediction and action generation jointly during training. At inference, it conditions action generation directly on visual features of the current observation. Despite differences in their conditioning backbones and training objectives, the flow-matching experts in these VLAs and WAMs all generate action chunks through repeated velocity prediction and numerical integration.

\paperparagraph{Efficient action generation.}
Recent studies have examined how reducing the number of integration steps affects control performance~\cite{whenone} and explored alternative ways to sample time steps during training to improve one-step generation~\cite{letsimple}. MeanFlow~\cite{geng2025meanflow} enables one-step generation by learning the average velocity over a time interval. For WAMs, Ma et al.~\cite{fastershallow} combine a lightweight action expert with cross-layer feature fusion, while Zhao et al.~\cite{fasterfuture} reduce inference cost by reusing future conditioning features and limiting interactions between video and action tokens. A complementary line of work uses teacher models to compress the generation process. Building on progressive distillation and consistency distillation~\cite{progdist,consistencymodels}, Consistency Policy~\cite{consistencypolicy} and OneDP~\cite{onedp} distill diffusion policies into few-step or one-step policies. Flash-WAM~\cite{flashwam}, 1Step-WAM~\cite{onestepwam}, and OSWAM~\cite{oswam} explore one-step generation in WAMs.

\paperparagraph{Action regression and distribution modeling.}
OpenVLA-OFT~\cite{oft} predicts the actions in a chunk in parallel from empty action embeddings. Light-WAM~\cite{lightwam} uses a query-pooling decoder for action regression. Quantile Head~\cite{quantilehead} and ESP~\cite{esp} model action distributions through quantile prediction and energy scores, respectively. We compare direct action prediction with several flow-matching formulations while preserving the original action expert architectures and Fast-WAM's video prediction objective. We also study when deterministic prediction remains effective given multiple expert routes to the same goal.

%% file: sec/3_method.tex
\section{Methodology}
\label{sec:method}
\subsection{Problem formulation and architecture}
\label{sec:problem}
Given conditioning information $\mathbf c$, including visual observations and a language instruction, the policy predicts a normalized action chunk $\mathbf a\in\mathbb R^{H\times d_a}$, where $H$ is the prediction horizon and $d_a$ is the number of active action dimensions. The robot executes the first $K$ actions, obtains a new observation, and replans. We denote the number of action expert calls per chunk by $N$. Holding $H$ and $K$ fixed across methods allows us to vary $N$ independently of the replanning frequency.

We compare action generation methods in Fast-WAM and a $\pi$-style VLA based on $\pi_{0.5}$~\cite{fastwamv2,pi05} (\figref{fig:models}). Both use an MoT architecture~\cite{mot} with separate parameters for the conditioning backbone and the action expert. In Fast-WAM, the expert accesses video features through shared attention. In the $\pi$-style VLA, it attends to a prefix of image and text tokens through self-attention. The backbone encodes the current inputs once per planning cycle. Each subsequent call to the expert reuses the conditioning keys and values cached at each layer. All methods preserve the original architecture and, in Fast-WAM, retain video prediction supervision during training.

\vspace{5pt}
\subsection{FlowMatching and DirectAct}
\label{sec:action_formulations}
As illustrated in \figref[(a)]{fig:overview}, our ten-step FlowMatching baseline starts from Gaussian noise and iteratively updates the action chunk ($N=10$). Given the same conditioning information, DirectAct predicts the entire chunk in a single forward pass ($N=1$).

\begingroup\displaywidowpenalty=10000
\paperparagraph{FlowMatching.}
Flow matching~\cite{lipman2023flow} defines a linear path between a demonstrated action chunk $\mathbf a$ and independent Gaussian noise $\epsilon\sim\mathcal N(\mathbf0,\mathbf I)$. We parameterize this path by $t\in[0,1]$, with data at $t=0$ and noise at $t=1$.
\begin{equation}
  \mathbf x_t=(1-t)\mathbf a+t\epsilon,
  \qquad \mathbf v=\epsilon-\mathbf a.
  \label{eq:interpolation}
\end{equation}\par\endgroup

The action expert $v_\theta(\mathbf x_t,t;\mathbf c)$ learns to predict the instantaneous velocity along this path by minimizing
\begin{equation}
 \mathcal L_{\mathrm{FM}}=
 \mathbb E\!\left[w(t)\cdot
 \ell\!\left(v_\theta(\mathbf x_t,t;\mathbf c),\mathbf v\right)\right].
 \label{eq:fm_loss}
\end{equation}
\appendixref{app:action_implementations} describes how we sample $t$ during training and choose the loss weights $w(t)$. At inference, we initialize $\mathbf x_1=\epsilon$ and take Euler steps on a decreasing time grid. Writing $\mathbf x^{(i)}=\mathbf x_{t_i}$, we obtain
\begin{equation}
 \mathbf x^{(i+1)}=\mathbf x^{(i)}
 +(t_{i+1}-t_i)\cdot v_\theta(\mathbf x^{(i)},t_i;\mathbf c).
 \label{eq:euler}
\end{equation}
We use the default of $N=10$ integration steps as our baseline and evaluate other step counts without retraining.

\enlargethispage{-1.4pt}\paperparagraph{DirectAct.}
To test whether the same expert architecture can predict an action chunk directly from the observation and task instruction, we remove the noise input and set the action content embeddings to zero \emph{after} the action projection. Positional encodings still distinguish the time steps within a chunk, and the expert receives visual and language features through the original conditioning interfaces. Both architectures retain their time conditioning modules. Because DirectAct does not sample a generation time, we fix the input to these modules at $t=0$.

We supervise the predictor $f_\theta$ directly with the demonstrated action chunk $\mathbf a$, yielding the objective
\begin{equation}
 \begin{aligned}
 \widehat{\mathbf a}&=f_\theta(\mathbf0,0;\mathbf c),\\
 \mathcal L_{\mathrm{DirectAct}}&=\mathbb E\!\left[
 \ell(\widehat{\mathbf a},\mathbf a)\right].
 \end{aligned}
 \label{eq:zero}
\end{equation}
The expert predicts all $H$ actions in a single forward pass. DirectAct requires no noise sampling, velocity integration, or teacher distillation.

\begin{figure*}[t]
\centering
\includegraphics[width=.94\textwidth]{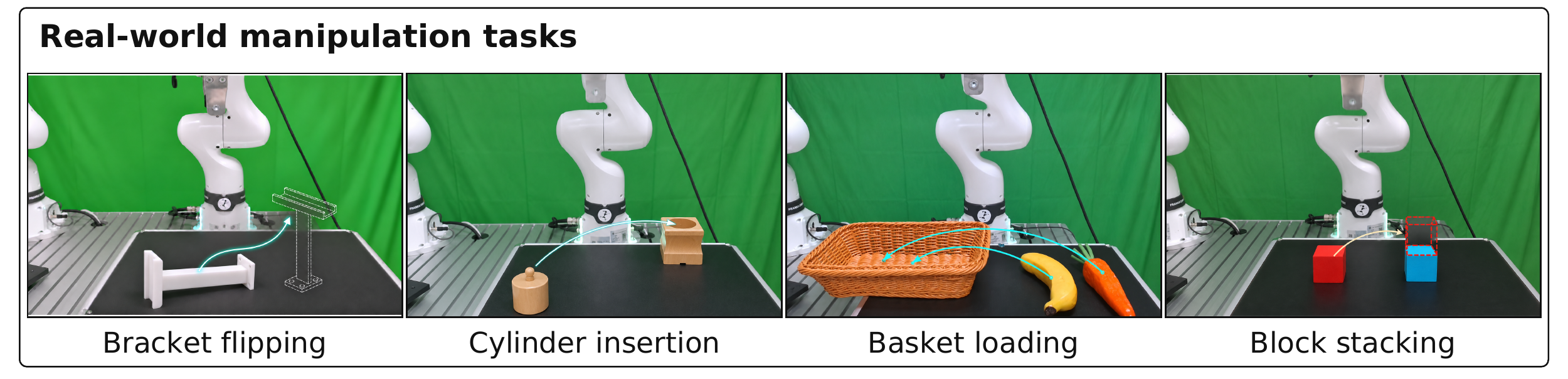}
\caption{\textbf{Four manipulation tasks on a Franka robot.} From left to right, the robot turns an inverted bracket upright, inserts a cylinder into a circular hole in a wooden base, places produce from the tabletop into a basket, and stacks a red block on a blue block. Arrows indicate the intended motion and translucent objects show the target poses.}
\label{fig:franka_task_preview}
\end{figure*}

\subsection{One-pass baselines}
We compare DirectAct with two other methods that generate a chunk in a single forward pass. Both retain the random noise input. They differ in whether the expert learns the average velocity over an interval or the instantaneous velocity at the noise endpoint.

\paperparagraph{MeanFlow.}
For $0\le r\le t\le1$, MeanFlow~\cite{geng2025meanflow} trains $u_\theta(\mathbf x_t,r,t;\mathbf c)$ to predict the average velocity over $[r,t]$. The identity relating average and instantaneous velocities gives the training target
\begin{equation}
 \begin{aligned}
 D_tu_\theta&=(\nabla_{\mathbf x}u_\theta)\mathbf v+
 \partial_tu_\theta,\\
 \mathbf u_{\mathrm{tgt}}&=\operatorname{sg}\!\left[
 \mathbf v-(t-r)\cdot D_tu_\theta\right].
 \end{aligned}
 \label{eq:meanflow_target}
\end{equation}
We compute the total derivative $D_tu_\theta$ using a Jacobian--vector product with tangent $(\mathbf v,0,1)$. Here $\operatorname{sg}$ denotes the stop-gradient operator. \appendixref{app:action_implementations} describes the sampling scheme and adaptive loss weighting. At inference, the predicted average velocity over $[0,1]$ gives the action chunk in one step.
\begin{equation}
 \widehat{\mathbf a}=\epsilon-
 u_\theta(\epsilon,0,1;\mathbf c).
 \label{eq:meanflow_sample}
\end{equation}

\paperparagraph{Endpoint one-step flow matching (Endpoint FM).}
We train a separate expert exclusively at $t=1$. The expert takes pure noise as its action input and predicts the velocity $\epsilon-\mathbf a$. We assign unit weight to the action loss.
\begin{equation}
 \begin{aligned}
 \mathcal L_{\mathrm{End}}&=\mathbb E\!\left[
 \ell\!\left(v^{\mathrm{end}}_\theta(\epsilon,1;\mathbf c),
 \epsilon-\mathbf a\right)\right],\\
 \widehat{\mathbf a}&=\epsilon-
 v^{\mathrm{end}}_\theta(\epsilon,1;\mathbf c).
 \end{aligned}
 \label{eq:endpoint}
\end{equation}

Under a loss that is symmetric in the residual, Endpoint FM is equivalent to noise-conditioned residual action regression. To see this, define $g_\theta(\epsilon;\mathbf c)=\epsilon-v^{\mathrm{end}}_\theta(\epsilon,1;\mathbf c)$. The velocity prediction error and the action prediction error differ only in sign, so the same objective can be written as
\begin{equation}
 \mathcal L_{\mathrm{End}}=\mathbb E\!\left[\ell\!\left(g_\theta(\epsilon;\mathbf c),\mathbf a\right)\right].
 \label{eq:endpoint_regression}
\end{equation}
Endpoint FM provides two complementary comparisons. First, one-step integration of conventional flow matching uses weights trained over the full time interval, whereas we train Endpoint FM only at the noise endpoint. Second, Endpoint FM and DirectAct both use the Huber loss ($\delta=1$)~\cite{huber} by default, averaged over active action dimensions and time steps. Endpoint FM predicts an action residual conditioned on random noise, while DirectAct predicts the action chunk directly from fixed zero content embeddings.

%% file: sec/4_experiments.tex
\setcounter{topnumber}{1}\suppressfloats[t]
\begin{table}[t]
\input{sec/table_robotwin}
\end{table}
\begin{table}[t]
\input{sec/table_libero}
\end{table}
\clubpenalty=10000\widowpenalty=10000
\setlength{\parskip}{1pt plus .8pt}
\section{Experiments}
\label{sec:experiments}

\input{sec/4_1_setup}
\input{sec/4_2_simulation}
\input{sec/4_3_analysis}

\begingroup
\linespread{1.00}\selectfont
\subsection{Real-world results}\label{sec:real_world}
\suppressfloats[t]
\begin{table}[t]
\centering
\captionof{table}{\textbf{Fast-WAM on four real-world Franka tasks.} Entries show successful trials out of total trials. Avg. is the mean success rate across the four tasks.}
\label{tab:franka_success}
\small
\renewcommand{\arraystretch}{1.17}
\setlength{\tabcolsep}{4pt}
\begin{tabular*}{1.0\linewidth}{@{\extracolsep{\fill}}lrr@{}}
\hline
Task & FlowMatching & DirectAct \\
\hline
Bracket flipping & 37/50 & \textbf{43/50} \\
Cylinder insertion & \textbf{50/50} & 41/50 \\
Basket loading & 42/50 & \textbf{45/50} \\
Block stacking & \textbf{50/50} & 48/50 \\
\hline
Avg. & \textbf{89.5\%} & 88.5\% \\
\hline
\end{tabular*}
\end{table}
\begin{table*}[t]
\centering
\input{sec/table_efficiency}
\end{table*}

We compare DirectAct and ten-step FlowMatching on four manipulation tasks using a Franka robot (\figref{fig:franka_task_preview}). We train both policies for 12 epochs and perform synchronous inference on an RTX 5090 with a prediction horizon of $H=32$ and an execution length of $K=16$. We evaluate each policy for 50 trials per task. DirectAct and FlowMatching achieve similar mean success rates across the four tasks, 88.5\% and 89.5\%, respectively (\tabref{tab:franka_success}).

Bracket flipping and basket loading require the robot to adjust its grasp to the orientation of the object. DirectAct succeeds in 86\% and 90\% of trials, respectively, compared with 74\% and 84\% for FlowMatching. In the trials shown in \figref{fig:franka_bracket_comparison}, DirectAct grasps the bracket and turns it upright, while FlowMatching fails to grasp the bracket and pushes it aside.

Cylinder insertion and block stacking also require precise alignment after grasping. FlowMatching succeeds in all 50 trials of each task. DirectAct succeeds in 41 trials of cylinder insertion and 48 trials of block stacking. In \figref{fig:franka_insert_comparison}, both policies move the cylinder above the hole. The wrist camera shows FlowMatching inserting the cylinder successfully. Under DirectAct, the cylinder remains off center and fails to enter the hole. \appendixref{app:real_world_sequences} shows additional real-world trials.
\par\endgroup

\subsection{Training and inference efficiency}\label{sec:inference_efficiency}

\begingroup\linespread{1.00}\selectfont
\paperparagraph{Training efficiency.}
Training time per update is similar for DirectAct and ten-step FlowMatching in all three settings (\tabref{tab:efficiency}, with timing details in \appendixref{app:optimization}). During training, FlowMatching predicts only the instantaneous velocity at a sampled time. It performs ten integration steps only at inference. MeanFlow training requires an additional computation, the directional derivative in Eq.~\eqref{eq:meanflow_target}. Relative to MeanFlow, DirectAct reduces training time per update by 11.4\% on RoboTwin and 39.0\% on LIBERO. Together with the learning curves in Section~\ref{sec:robotwin_learning}, these timings show that DirectAct reaches high closed-loop success rates earlier than ten-step FlowMatching on RoboTwin at a similar cost per update.

\begingroup
\paperparagraph{Inference efficiency.}
Relative to ten-step FlowMatching, DirectAct speeds up the Fast-WAM action expert by $9.24\times$ on RoboTwin and $9.47\times$ on the real robot. The corresponding speedups for the full policy are $1.98\times$ and $1.95\times$. For the $\pi$-style VLA on LIBERO, the speedups are $7.74\times$ for the action expert and $1.19\times$ for the full policy. DirectAct, MeanFlow, and Endpoint FM each require a single forward pass of the expert and have similar inference latencies. Among these methods, DirectAct achieves close to the best overall success rate on both simulation benchmarks.
\par\endgroup
\par\endgroup

%% file: sec/table_robotwin.tex
\captionsetup{hypcap=false}

\centering
\captionof{table}{\textbf{Fast-WAM on RoboTwin.} $N$ is the number of action expert calls per chunk. Avg. is the mean success rate (\%) across the two domains. Gray rows vary only the number of integration steps. Bold and underlined values rank first and second, respectively.}
\label{tab:robotwin_action_generation}

\small
\renewcommand{\arraystretch}{1.20}
\setlength{\tabcolsep}{2pt}
\begin{tabular*}{\linewidth}{@{\extracolsep{\fill}}lcrrr@{}}
\hline
Method & $N$ & Clean & Rand. & Avg. \\
\hline
FlowMatching & 10 & \textbf{91.82} & \textbf{90.70} & \textbf{91.26} \\
 & \textcolor[gray]{0.4}{1} & \textcolor[gray]{0.4}{79.15} & \textcolor[gray]{0.4}{78.97} & \textcolor[gray]{0.4}{79.06} \\
 & \textcolor[gray]{0.4}{2} & \textcolor[gray]{0.4}{89.15} & \textcolor[gray]{0.4}{88.30} & \textcolor[gray]{0.4}{88.73} \\
 & \textcolor[gray]{0.4}{4} & \textcolor[gray]{0.4}{90.55} & \textcolor[gray]{0.10}{\underline{90.67}} & \textcolor[gray]{0.4}{90.61} \\
 & \textcolor[gray]{0.4}{8} & \textcolor[gray]{0.4}{91.52} & \textcolor[gray]{0.4}{90.30} & \textcolor[gray]{0.4}{90.91} \\
\hline
DirectAct & 1 & \underline{91.58} & 90.48 & \underline{91.03} \\
MeanFlow & 1 & 79.30 & 78.97 & 79.14 \\
Endpoint FM & 1 & 89.91 & 87.88 & 88.89 \\
\hline
\end{tabular*}

%% file: sec/table_libero.tex
\centering
\captionof{table}{\textbf{$\pi$-style VLA on LIBERO.} $N$ is the number of action expert calls per chunk. Avg. is the mean success rate (\%) across the four suites. Bold and underlined values rank first and second, respectively.}

\label{tab:libero_action_generation}
\small
\renewcommand{\arraystretch}{1.20}
\setlength{\tabcolsep}{1pt}
\begin{tabular*}{\linewidth}{@{\extracolsep{\fill}}lcrrrrr@{}}
\hline
Method & $N$ & Spatial & Object & Goal & Long & Avg. \\
\hline
FlowMatching & 10 & 95.10 & \textbf{97.80} & 93.80 & 87.20 & 93.48 \\
\hline
DirectAct & 1 & \textbf{97.10} & 95.00 & \underline{95.80} & \underline{88.70} & \underline{94.15} \\
MeanFlow & 1 & \underline{95.40} & \underline{97.20} & \textbf{96.40} & \textbf{89.60} & \textbf{94.65} \\
Endpoint FM & 1 & 94.40 & 92.40 & 86.40 & 87.50 & 90.18 \\
\hline
\end{tabular*}

%% file: sec/4_1_setup.tex
\subsection{Experimental setup}
\label{sec:setup}
Our primary experiments use Fast-WAM on RoboTwin to compare control performance, convergence speed, and the ability to learn from multi-route demonstrations. We evaluate a $\pi$-style VLA on LIBERO to test whether DirectAct also works in a different architecture. We further evaluate Fast-WAM on four real-world manipulation tasks.

\paperparagraph{Simulation benchmarks and data.}
We use the preprocessed demonstrations released by the Fast-WAM authors~\cite{fastwamv2} for two simulation benchmarks, RoboTwin 2.0~\cite{robotwin2025} for bimanual manipulation and LIBERO~\cite{libero2023} for single-arm manipulation. RoboTwin comprises 50 tasks. The Clean domain retains the default appearance and lighting, while the Randomized domain varies backgrounds, tabletops, lighting, and distractors. The two domains provide 27,225 training trajectories in total. LIBERO comprises four suites of ten tasks each. The Spatial, Object, Goal, and Long suites focus on spatial relations, target objects, task goals, and long-horizon manipulation, respectively. We train jointly on 1,712 demonstrations from the four suites. \appendixref{app:experimental_details} provides example scenes and data splits. For the controlled study of multi-route demonstrations, we construct separate training sets for five RoboTwin tasks that admit different expert routes (Section~\ref{sec:analysis}).

\enlargethispage{-35pt}\paperparagraph{Real-world data.}
We collected 1,000 demonstrations on a Franka robot (\figref{fig:franka_task_preview}), including 200 for bracket flipping, 200 for cylinder insertion, 400 for basket loading, and 200 for block stacking. The policy predicts eight-dimensional actions from images captured by the main and wrist cameras, the robot's proprioceptive state, and a language instruction.

\paperparagraph{Models and training protocol.}
We initialize both models with general-purpose pretrained weights. Neither model uses weights from a policy pretrained on robot actions. Within each setting, we hold the training data, initialization of shared components, and training budget fixed across methods. At evaluation, all methods use the same prediction horizon and execution length. \appendixref{app:training_evaluation} describes the implementations and the training and evaluation protocols.

%% file: sec/4_2_simulation.tex
\setcounter{dbltopnumber}{1}
\begin{figure*}[t]
\centering
\includegraphics[width=1.0\textwidth]{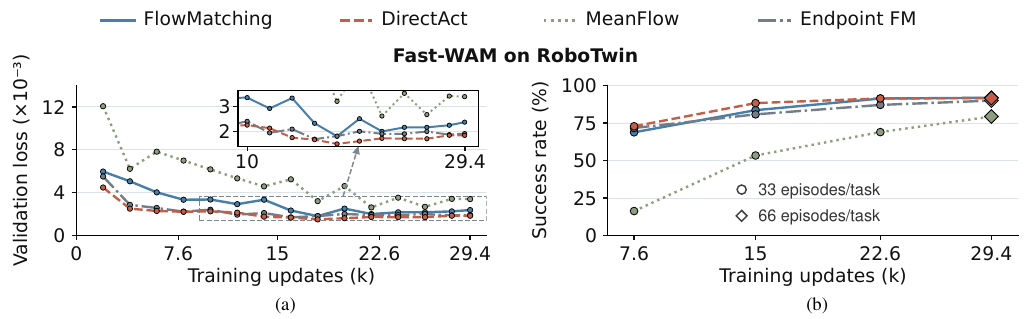}
\captionof{figure}{\textbf{Learning dynamics of Fast-WAM on RoboTwin.} (a) Validation Huber loss on full action chunks. (b) Closed-loop success rate in the Clean domain. \tabref{tab:robotwin_learning_results} reports results at each checkpoint.}
\label{fig:robotwin_learning_dynamics}
\end{figure*}
\enlargethispage{-35pt}\subsection{Simulation results}
\label{sec:main_simulation_results}
We compare closed-loop success rates on RoboTwin and LIBERO to determine how closely a single forward pass of the action expert can approach the performance of ten-step flow matching. Appendices~\ref{app:pertask_main_results} and~\ref{app:loss} report per-task results and the effect of the regression loss, respectively.

\subsubsection{Fast-WAM on RoboTwin}
\label{sec:fastwam_robotwin}
\label{sec:robotwin_methods}

With the FlowMatching weights held fixed, reducing the number of integration steps from ten to four lowers the mean success rate only slightly, from 91.26\% to 90.61\% (\tabref{tab:robotwin_action_generation}). The rate drops to 88.73\% with two steps and 79.06\% with one. The reduction from two steps to one alone accounts for a drop of 9.67 percentage points.

Even with a single forward pass per action chunk, performance varies substantially across methods. MeanFlow achieves a mean success rate of 79.14\%, close to that of one-step integration. Endpoint FM, trained specifically at the noise endpoint, reaches 88.89\%. DirectAct achieves 91.03\%, comparable to eight-step FlowMatching and less than 0.25 percentage points below the ten-step baseline.

\subsubsection{\texorpdfstring{$\pi$-style VLA on LIBERO}{pi-style VLA on LIBERO}}
\label{sec:pi05_libero}
\label{sec:libero_methods}

MeanFlow achieves the highest mean success rate on LIBERO at 94.65\% (\tabref{tab:libero_action_generation}). DirectAct reaches 94.15\%, ahead of ten-step FlowMatching at 93.48\% and just 0.50 percentage points behind MeanFlow. DirectAct ranks first on Spatial and second on both Goal and Long. Although the methods rank differently across benchmarks, DirectAct comes close to the highest closed-loop success rate in both architectures.

%% file: sec/4_3_analysis.tex
\enlargethispage{-40pt}\subsection{Analysis}\label{sec:analysis}
We use Fast-WAM on RoboTwin to examine how quickly each policy learns, how the distribution of expert routes affects closed-loop performance, and how initial actions influence subsequent execution. RoboTwin allows us to generate different expert trajectories from the same simulator state and to replace the policy's initial actions during closed-loop evaluation.

\subsubsection{Convergence speed}\label{sec:robotwin_learning}

\begin{table*}[t]
\centering
\begingroup
\centering
\captionof{table}{\textbf{Five controlled training recipes.} Each recipe includes 200 Clean and 200 Randomized demonstrations per task. Scene counts are per domain.}
\label{tab:recipes}
\setlength{\tabcolsep}{1.2pt}
\renewcommand{\arraystretch}{1.18}\small
\begin{tabular*}{\linewidth}{@{\extracolsep{\fill}}clrrl@{}}
\toprule
Recipe & Route assignment & Scenes & A/B (\%) & Demonstrations per scene \\
\midrule
1 & Single route & 200 & 100/0 & A \\
2 & Mixed across scenes & 200 & 75/25 & A or B \\
3 & Mixed across scenes & 200 & 50/50 & A or B \\
4 & Distinct routes per scene & 100 & 50/50 & A and B \\
5 & Repeated route per scene & 100 & 50/50 & Two A or two B \\
\bottomrule
\end{tabular*}\par
\endgroup
\par\vspace{10pt}
{\centering
\captionof{table}{\textbf{Closed-loop success rates (\%) by training recipe.} Avg. gives equal weight to the Clean and Randomized domains. We report means $\pm$ standard deviations across three training seeds. \appendixref{app:multi_tasks} reports per-task results.}
\label{tab:multimodal_results}
\renewcommand{\arraystretch}{1.22}\fontsize{9}{10.5}\selectfont
\setlength{\tabcolsep}{7pt}
\begin{tabular*}{\textwidth}{@{\extracolsep{\fill}}clcccc@{}}
\toprule
Recipe & Domain & FlowMatching & DirectAct & MeanFlow & Endpoint FM \\
\midrule
1 & Clean & \underline{95.05} ± 2.88 & \textbf{98.59} ± 0.17 & 83.84 ± 4.04 & 92.22 ± 1.37 \\
 & Rand. & \underline{92.32} ± 2.27 & \textbf{95.25} ± 2.02 & 79.49 ± 6.02 & 87.68 ± 1.49 \\
 & Avg. & \underline{93.69} ± 2.58 & \textbf{96.92} ± 1.07 & 81.67 ± 4.99 & 89.95 ± 1.03 \\
\addlinespace[3pt]2 & Clean & \underline{91.72} ± 1.67 & \textbf{95.25} ± 1.22 & 76.97 ± 4.46 & 73.54 ± 7.51 \\
 & Rand. & \underline{90.51} ± 1.53 & \textbf{93.13} ± 0.76 & 72.93 ± 4.29 & 82.12 ± 4.81 \\
 & Avg. & \underline{91.11} ± 1.58 & \textbf{94.19} ± 0.44 & 74.95 ± 4.38 & 77.83 ± 5.31 \\
\addlinespace[3pt]3 & Clean & \textbf{92.02} ± 1.15 & \underline{89.80} ± 1.53 & 78.79 ± 5.17 & 74.04 ± 11.11 \\
 & Rand. & \textbf{86.46} ± 3.32 & \textbf{86.46} ± 1.22 & 76.46 ± 4.31 & 71.11 ± 6.13 \\
 & Avg. & \textbf{89.24} ± 1.54 & \underline{88.13} ± 0.32 & 77.63 ± 4.72 & 72.58 ± 8.03 \\
\addlinespace[3pt]4 & Clean & \textbf{94.44} ± 1.78 & 74.85 ± 3.08 & \underline{75.86} ± 2.35 & 57.78 ± 7.11 \\
 & Rand. & \textbf{86.67} ± 0.80 & \underline{75.66} ± 1.72 & 75.35 ± 1.95 & 56.46 ± 7.91 \\
 & Avg. & \textbf{90.56} ± 0.49 & 75.25 ± 1.83 & \underline{75.61} ± 1.45 & 57.12 ± 6.50 \\
\addlinespace[3pt]5 & Clean & \textbf{88.28} ± 2.02 & \underline{86.87} ± 3.35 & 60.81 ± 6.02 & 65.86 ± 1.06 \\
 & Rand. & \textbf{81.52} ± 0.80 & \underline{81.41} ± 0.63 & 64.04 ± 4.60 & 62.32 ± 1.56 \\
 & Avg. & \textbf{84.90} ± 1.32 & \underline{84.14} ± 1.89 & 62.42 ± 5.31 & 64.09 ± 0.52 \\
\bottomrule
\end{tabular*}
\par}
\end{table*}
We track all four methods over the course of training on the 50 RoboTwin tasks. To compare action prediction accuracy under a common metric, we compute the Huber loss over the full predicted action chunk using a fixed window from each of 275 held-out trajectories. Validation loss falls fastest for DirectAct and Endpoint FM (\figref[(a)]{fig:robotwin_learning_dynamics}). After roughly 8,000 updates, both have lower validation loss than ten-step FlowMatching achieves at the end of training. FlowMatching gradually closes the gap, while MeanFlow's loss declines more slowly and fluctuates more throughout training.

DirectAct's advantage over Endpoint FM becomes apparent in closed-loop evaluations on RoboTwin Clean (\figref[(b)]{fig:robotwin_learning_dynamics}). Although the two methods have similar validation losses, DirectAct reaches 88.24\% success after 15,000 updates, about 7.5 percentage points ahead of Endpoint FM and 4.7 points ahead of ten-step FlowMatching. At this point, roughly halfway through training, DirectAct is already within 3.5 points of its final success rate. At 22,600 updates, DirectAct and FlowMatching both exceed 91\%, while MeanFlow reaches 68.91\%. \space

\enlargethispage{-40pt}\subsubsection{Learning from multi-route demonstrations}
\label{sec:conditional_multimodality}
When several actions are valid for the same observation, a deterministic regressor may predict an action that falls between those demonstrated along different routes. We ask which distributions of demonstrations give rise to this behavior and how it affects DirectAct's closed-loop performance. We select five RoboTwin tasks, each with two valid expert routes, A and B. For each task, we choose one scene and execute the elementwise mean of the two demonstrated actions at each time step. This replay fails in four of the five tasks and succeeds only in the task of placing a bottle on a pad (\appendixref{app:construction}).

To distinguish route diversity across scenes from ambiguity at a given observation, we construct five training recipes with a fixed demonstration budget (\tabref{tab:recipes}). Recipes 1--3 assign one route to each scene and progressively increase the proportion of demonstrations that follow route B. Recipes 4 and 5 use the same scenes and the same overall proportions of A and B. Under Recipe 4, we demonstrate both routes from the same branching state in each scene. Under Recipe 5, we demonstrate the same route twice per scene.

\begin{figure*}[t]
\centering
\includegraphics[width=.93\textwidth]{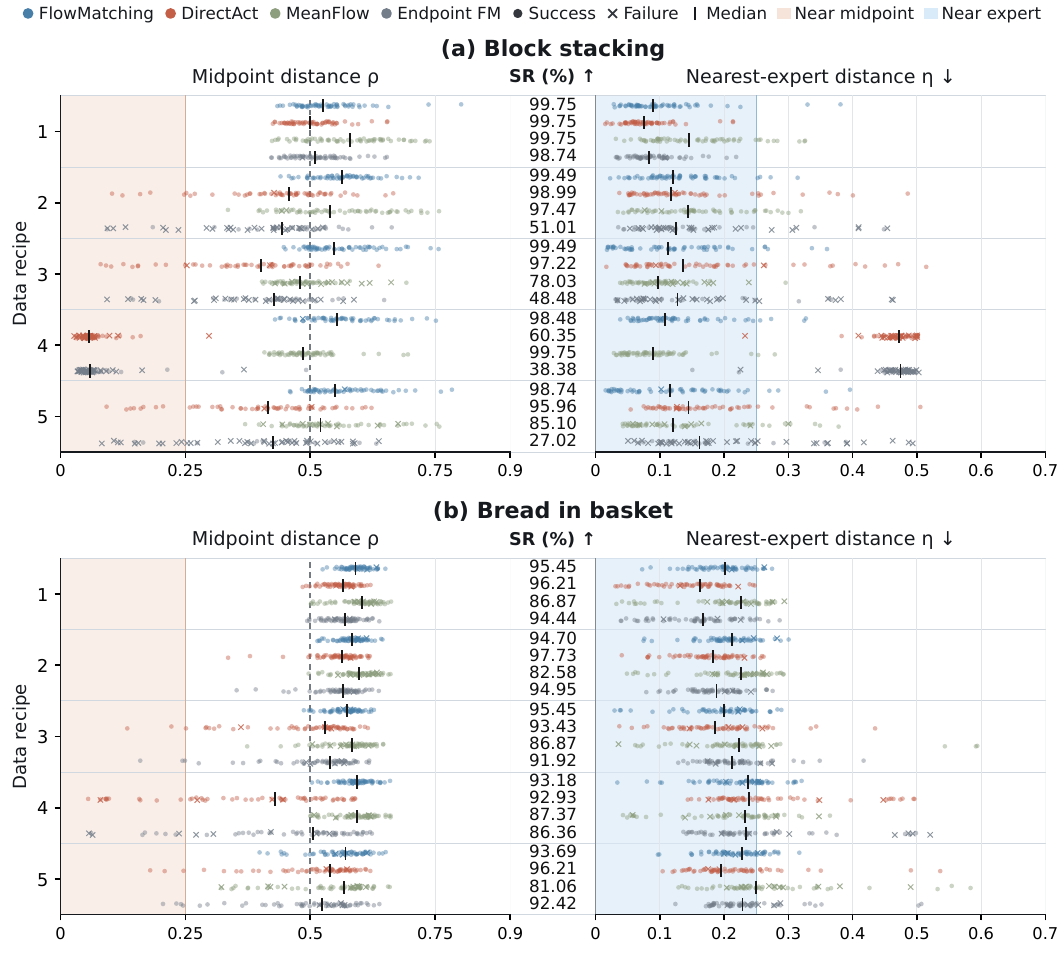}
\captionof{figure}{\textbf{Predicted action prefixes and closed-loop success across training recipes.} We pool trials from the Clean and Randomized domains. The left and right panels show the midpoint distance $\rho$ and nearest-expert distance $\eta$, respectively. Shading indicates the corresponding neighborhoods, and the dashed line marks $\rho=0.5$. Black ticks mark median distances and SR denotes the success rate, both computed over all trials in each group. \appendixref{app:distances} gives the definitions and distributions for all five tasks.}
\label{fig:stacking_mechanism}
\end{figure*}

\par
\par\penalty-10000\enlargethispage{-20pt}\begingroup
With the demonstration budget held fixed, all four methods achieve their highest mean success rates under Recipe 1, which uses only route A (\tabref{tab:multimodal_results}). DirectAct ranks first under Recipes 1 and 2. When A and B are equally frequent but only one route is demonstrated per scene, DirectAct trails ten-step FlowMatching by just 1.11 percentage points under Recipe 3 and 0.76 points under Recipe 5. DirectAct outperforms both MeanFlow and Endpoint FM under all four of these recipes.

The methods respond differently when both routes are demonstrated in the same scene. Switching from Recipe 5 to Recipe 4 lowers the mean success rates of DirectAct and Endpoint FM by 8.89 and 6.97 percentage points, respectively, but raises those of FlowMatching and MeanFlow by 5.66 and 13.18 points. Most of the decline for DirectAct comes from the block-stacking task, where its success rate falls from 95.96\% to 60.35\%. The change is less than 5 percentage points on each of the other four tasks (\appendixref{app:multi_tasks}).
\par\endgroup

\par We compare two tasks in which the expert routes diverge in different ways (\figref{fig:stacking_mechanism}). In the block-stacking task, the two routes use different arms to grasp the same block. In the bread-placement task, they differ in the order in which the two arms place the bread into the basket. We refer to the first 24 predicted actions as the \emph{action prefix}. We measure its distance $\rho$ to the midpoint of the two expert prefixes and its distance $\eta$ to the nearer of the two. We normalize both distances by the distance between the expert prefixes. A prediction that coincides with either expert prefix has $\rho=0.5$ and $\eta=0$.

\begin{table*}[t]
\centering
\captionof{table}{\textbf{Closed-loop success rates (\%) under action prefix interventions.} Orig. denotes unassisted execution on the same scenes. Exp. averages success rates with expert prefixes A and B. Mid. uses their elementwise mean. Bold and underlined values rank first and second, respectively.}
\label{tab:prefix}
\small\renewcommand{\arraystretch}{1.18}\setlength{\tabcolsep}{3.6pt}
\begin{tabular*}{\linewidth}{@{\extracolsep{\fill}}l*{9}{r}@{}}
\toprule
&\multicolumn{3}{c}{Recipe 3}&\multicolumn{3}{c}{Recipe 4}&\multicolumn{3}{c}{Recipe 5}\\
\cmidrule(lr){2-4}\cmidrule(lr){5-7}\cmidrule(lr){8-10}
Method & Orig. & Exp. & Mid. & Orig. & Exp. & Mid. & Orig. & Exp. & Mid. \\
\midrule
FlowMatching & \textbf{88.50} & \underline{92.33} & \textbf{79.83} & \textbf{89.33} & \textbf{92.17} & \textbf{79.17} & \underline{84.67} & \underline{90.50} & \textbf{74.33} \\
DirectAct & \underline{88.33} & \textbf{95.42} & \underline{79.50} & 74.00 & \underline{91.42} & 67.83 & \textbf{85.83} & \textbf{92.17} & \underline{71.83} \\
MeanFlow & 78.50 & 83.08 & 70.67 & \underline{75.33} & 78.92 & \underline{68.50} & 62.33 & 65.17 & 58.83 \\
Endpoint FM & 72.00 & 84.92 & 62.00 & 55.17 & 75.17 & 49.67 & 65.50 & 79.17 & 49.83 \\
\bottomrule
\end{tabular*}
\end{table*}
\enlargethispage{-20pt}\begingroup\interlinepenalty=10000In the block-stacking task (\figref[(a)]{fig:stacking_mechanism}), most DirectAct prefixes lie close to one of the two expert prefixes under Recipes 1, 2, 3, and 5. Closed-loop success exceeds 95\% under each of these recipes. Under Recipe 4, the prefixes predicted by DirectAct and Endpoint FM tend toward the midpoint, while those predicted by FlowMatching and MeanFlow remain close to the expert demonstrations.\par
\uchyph=0\emergencystretch=1em
\parfillskip=0pt plus .78\linewidth
In the bread-placement task (\figref[(b)]{fig:stacking_mechanism}), DirectAct exceeds 92\% success under all five recipes. Its median distance to the midpoint is consistently lower than MeanFlow's, yet it has the smallest median distance to the nearer expert under four of the five recipes. Under Recipe 4, all four methods have similar median values of $\eta$. DirectAct achieves 92.93\% success, close to the 93.18\% of ten-step FlowMatching and above the 87.37\% of MeanFlow. \space
\par\endgroup
\begingroup
\linespread{1.0}\selectfont
\subsubsection{Effect of initial actions on task success}
\label{sec:early}\clubpenalty=10000\hyphenpenalty=400\emergencystretch=.7em
\figref{fig:stacking_mechanism} shows that policies whose action prefixes lie closer to an expert demonstration generally succeed more often. Yet methods with similar nearest-expert distances can still differ in closed-loop performance. To examine how the initial actions affect subsequent control, we replace the action prefix under Recipes 3--5. For each task and domain, we select 20 of the 66 scenes evaluated in \tabref{tab:multimodal_results} and use the same subset across methods and training seeds. Starting from the branching state, we execute the first 24 actions of expert route A, those of route B, or their elementwise mean $M$. The policy then receives a fresh observation and takes over in closed loop.

Replacing the policy's own prefix with the elementwise mean of the two expert prefixes lowers the mean success rate of every method under all three recipes (\tabref{tab:prefix}). The choice of initial actions thus affects subsequent control across all four methods.

\begingroup\hyphenpenalty=10000\emergencystretch=1.5em
With expert guidance, DirectAct exceeds 91\% success under all three recipes and ranks first under Recipes 3 and 5. Under Recipe 4, where both routes are demonstrated in each scene, expert guidance raises DirectAct's success rate from 74.00\% to 91.42\%. The gap to ten-step FlowMatching narrows from 15.33 to 0.75 percentage points. DirectAct and MeanFlow achieve similar success rates without guidance under this recipe. With identical expert guidance, however, DirectAct leads MeanFlow by 12.5 percentage points. Endpoint FM achieves 75.17\% success under the same conditions.
\par\endgroup

To distinguish the effect of expert guidance from that of replanning earlier, we fix the first replanning step at 12 and compare the policy and expert prefixes at that length. Relative to DirectAct's own prefix, the expert prefix changes the success rate by less than 1 percentage point under Recipes 3 and 5 but raises it by 9.42 points under Recipe 4 (\appendixref{app:guidance}).
\par\endgroup

%% file: sec/table_efficiency.tex
\centering
\begingroup

\captionof{table}{\textbf{Training time per update (s/step) and inference latency (ms).} We time the action expert and the full policy separately. We train Fast-WAM on TPU v5e-64 and the $\pi$-style VLA on TPU v4-32. We measure inference latency on an A100 for simulation and an RTX 5090 for real-world control.}

\label{tab:training_update_time}
\label{tab:efficiency}
\endgroup
\small
\renewcommand{\arraystretch}{1.12}
\setlength{\tabcolsep}{1pt}
\begin{tabular*}{\textwidth}{@{\extracolsep{\fill}}lrcrrcrrcr@{}}
\hline
 & \multicolumn{3}{c}{Fast-WAM / RoboTwin} & \multicolumn{3}{c}{$\pi$-style VLA / LIBERO} & \multicolumn{3}{c}{Fast-WAM / Real-World} \\
\cmidrule(lr){2-4}\cmidrule(lr){5-7}\cmidrule(lr){8-10}
Method & Training $\downarrow$ & Action Expert $\downarrow$ & Policy $\downarrow$ & Training $\downarrow$ & Action Expert $\downarrow$ & Policy $\downarrow$ & Training $\downarrow$ & Action Expert $\downarrow$ & Policy $\downarrow$ \\
\hline
FlowMatching & 3.196 & 73.664 & 144.298 & 2.324 & 26.177 & 79.244 & 1.290 & 47.883 & 87.633 \\
DirectAct & 3.195 & 7.969 & 72.789 & 2.300 & 3.383 & 66.413 & 1.290 & 5.056 & 44.895 \\
MeanFlow & 3.607 & 8.271 & 78.869 & 3.771 & 3.412 & 66.510 & --- & --- & --- \\
Endpoint FM & 3.194 & 8.188 & 76.977 & 2.299 & 3.289 & 65.388 & --- & --- & --- \\
\hline
\end{tabular*}

%% file: sec/5_discussion.tex
\section{Discussion}
\label{sec:discussion}

\begingroup
\linespread{.978}\selectfont
\renewcommand{\paperparagraph}[1]{\par\addvspace{3pt plus 1pt}\noindent\textbf{#1}\hspace{.65em}\ignorespaces}
\paperparagraph{Direct prediction vs. denoising.}
Reducing the number of integration steps lowers inference cost but leaves the flow-matching objective unchanged. The expert still learns the instantaneous velocity along a generative path. DirectAct aligns the training objective with single-pass inference by supervising the full action chunk directly. Although the relative performance of single-pass methods varies across benchmarks, DirectAct achieves closed-loop success rates close to the best observed in each architecture and converges quickly on RoboTwin. The RoboTwin results show that, given a single forward pass of the expert, learning to predict the action chunk directly from observations is more effective than taking one integration step with weights trained by conventional flow matching.

\paperparagraph{The role of noise conditioning.}
Endpoint FM can be viewed both as one-step flow matching at the noise endpoint and as noise-conditioned residual action regression. Because the noise is sampled independently of the demonstration, an optimal regression predictor can ignore it once the observation is given. On RoboTwin, the validation losses of DirectAct and Endpoint FM fall at similar rates, yet DirectAct reaches high closed-loop success rates earlier in training. At the end of training, DirectAct also achieves higher success rates than Endpoint FM on both RoboTwin and LIBERO. These results support using fixed zero content embeddings when supervising action chunks directly.

\paperparagraph{Multi-route control.}
When only one route is demonstrated per scene, DirectAct achieves closed-loop success rates comparable to or higher than those of ten-step flow matching. When multiple expert routes share the same initial observation, expert guidance can substantially narrow the gap between the two methods, depending on the length of the expert prefix. Under Recipe 4, we still observe a substantial gain for DirectAct with 12 expert actions when we hold the first replanning step fixed. These findings suggest that selecting an initial route and executing the subsequent actions may place different demands on a policy.

\paperparagraph{Implications for data collection.}
For a fixed demonstration budget and fixed proportions of the two expert routes, all four methods achieve higher closed-loop success rates when demonstrations cover more training scenes (Recipe 3 versus Recipe 5). All four also achieve their highest mean success rates under the recipe that uses route A alone. These findings suggest prioritizing broad scene coverage when collecting demonstrations and, where the task permits, keeping the demonstration strategy consistent.

\paperparagraph{Limitations and future work.}
We evaluate DirectAct in two MoT architectures on two simulation benchmarks and four real-world tasks. Our analysis of multi-route demonstrations focuses on Fast-WAM and five RoboTwin tasks. How well these findings extend to large-scale robot pretraining, transfer across embodiments, and complex long-horizon manipulation remains an open question. The prefix interventions motivate further study of how to combine high-level route selection with deterministic action execution. DirectAct also retains the original flow-matching expert architecture. Simplifying the expert specifically for single-pass prediction could further reduce inference cost.
\par\endgroup

%% file: sec/6_conclusion.tex
\section{Conclusion}
\label{sec:conclusion}

We investigated whether action experts in existing WAMs and VLAs require iterative denoising. DirectAct learns from direct supervision on demonstrated action chunks and predicts the full sequence in a single forward pass. It achieves control performance comparable to that of ten-step flow matching on RoboTwin, LIBERO, and four real-world Franka tasks. Relative to ten-step flow matching, DirectAct speeds up the action expert by $7.74$--$9.47\times$ and the full policy by $1.19$--$1.98\times$ while maintaining a similar training time per update.

DirectAct also converges faster on RoboTwin. In controlled experiments with multi-route demonstrations, its closed-loop success rate is comparable to or higher than that of ten-step flow matching when only one route is demonstrated per scene. Taken together, these results suggest that iterative denoising is not a prerequisite for effective action generation in the WAM and VLA architectures studied here.

%% file: sec/A_implementation.tex
\section{Implementation and evaluation details}
\label{app:training_evaluation}
\subsection{Benchmarks and training data}
\label{app:experimental_details}
\begin{center}
\includegraphics[width=\textwidth]{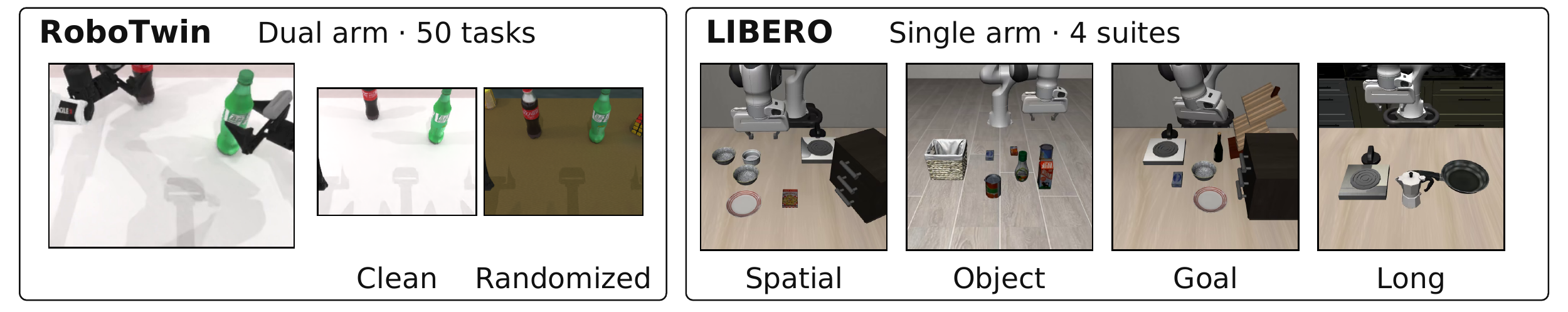}
\captionof{figure}{\textbf{Example scenes from the simulation benchmarks.} RoboTwin retains the default appearance and lighting in the Clean domain and varies backgrounds, tabletops, lighting, and distractors in the Randomized domain. The four LIBERO suites focus on spatial relations, target objects, task goals, and long-horizon manipulation, respectively.}
\label{fig:benchmark_scenes}
\end{center}
\paperparagraph{Training data.}
Each RoboTwin task has 50 Clean and 500 Randomized demonstrations. We reserve 275 of the 27,500 trajectories for validation and train on the remaining 2,477 Clean and 24,748 Randomized trajectories. The LIBERO Spatial, Object, Goal, and Long suites contain 434, 457, 433, and 388 demonstrations, respectively. For real-world training, we pair each command sent to the robot with the most recent images and proprioceptive state available before the command was issued. We construct the multi-route training sets separately (\appendixref{app:construction}).

\paperparagraph{Action normalization.}
Fast-WAM subtracts the mean and divides by the standard deviation separately for each dimension of the action and proprioceptive state, then clips the normalized values to $[-5,5]$. On LIBERO, the $\pi$-style VLA linearly maps the 1st and 99th percentiles of each dimension to $-1$ and $1$, respectively. All methods within a setting share the same normalization statistics.

\subsection{Action generation implementations}
\label{app:action_implementations}
We implement all four methods in JAX, retaining the original rotary positional embeddings (RoPE)~\cite{roformer} and time conditioning interfaces. The $\pi$-style VLA incorporates time through adaptive RMSNorm. \tabref{tab:methods_impl} lists the inputs and prediction targets. \tabref{tab:time_encoding} gives the time schedules for FlowMatching and MeanFlow.

\par\smallskip{\centering
\captionof{table}{\textbf{Training and inference for the four methods.} $N$ denotes the number of action expert calls per chunk at inference.}
\label{tab:methods_impl}
\small\setlength{\tabcolsep}{3pt}\renewcommand{\arraystretch}{1.32}
\begin{tabular*}{\textwidth}{@{\extracolsep{\fill}}llllc@{}}
\toprule
Method & Action input & Time condition & Prediction target & $N$ \\
\midrule
FlowMatching & $\mathbf x_t$ & $t$ & Instantaneous velocity & 10 \\
DirectAct & Zero content & $0$ & Action chunk & 1 \\
MeanFlow & $\mathbf x_t$ & $t,\,t-r$ & Average velocity & 1 \\
Endpoint FM & $\epsilon$ & $1$ & Endpoint velocity & 1 \\
\bottomrule
\end{tabular*}
\par}\smallskip

\par\smallskip{\centering
\captionof{table}{\textbf{Time sampling and encoding.} We use $\phi(u)=5u/(1+4u)$, $u\sim\mathcal U(0,1)$, and $b\sim\mathrm{Beta}(1.5,1)$. The inference grid spans $i=0,\ldots,N$.}
\label{tab:time_encoding}
\small\setlength{\tabcolsep}{3pt}\renewcommand{\arraystretch}{1.32}
\begin{tabular*}{\textwidth}{@{\extracolsep{\fill}}lll@{}}
\toprule
Setting & Fast-WAM & $\pi$-style VLA \\
\midrule
FlowMatching training time $t$ & $\phi(u)$ & $0.001+0.999b$ \\
FlowMatching inference grid $t_i$ & $\phi(1-i/N)$ & $1-i/N$ \\
FlowMatching time encoding input & $1000t$ & $t$ \\
MeanFlow time and interval encoding inputs & $(t,t-r)$ & $10^{-3}(t,t-r)$ \\
\bottomrule
\end{tabular*}
\par}\smallskip

\paperparagraph{FlowMatching.}
We use Fast-WAM's original time schedule and the OpenPI time schedule for the $\pi$-style VLA. Fast-WAM weights the mean squared velocity error by $w(t)\propto\exp[-2(t-0.5)^2]-\exp(-0.5)$. We normalize these weights to have mean 1 on a 1,000-step grid transformed by $\phi$. The $\pi$-style VLA uses $w(t)=1$.

\clearpage\paperparagraph{MeanFlow.}
We apply a sigmoid to two independent draws from $\mathcal N(-0.4,1)$ and sort the results so that $r\le t$. We then set $r=t$ with probability $75\%$. We initialize the output layer of the interval encoder to zero. The scaling in \tabref{tab:time_encoding} applies only to the time and interval encodings. Interpolation, differentiation, and integration all use time variables in $[0,1]$.
Let $e$ be the mean squared error between the prediction and the target in Eq.~\eqref{eq:meanflow_target}, averaged over active action dimensions and time steps. We use the adaptively weighted loss
\begin{equation}
 \mathcal L_{\mathrm{MF}}=\mathbb E\!\left[
 \operatorname{sg}\!\left((e+10^{-3})^{-p}\right)\cdot e\right],\qquad p=1.
 \label{eq:meanflow_loss}
\end{equation}
\subsection{Training configurations}
\label{app:optimization}
Within each experiment, all methods share the training and deployment settings in \tabref{tab:main_training_configuration}.
\begin{center}
\captionof{table}{\textbf{Training and deployment configurations for the main and multi-route experiments.}}
\label{tab:main_training_configuration}\label{tab:controlled_training}
\label{app:checkpoints_precision}
\small\renewcommand{\arraystretch}{1.32}
\setlength{\tabcolsep}{2pt}
\begin{tabular*}{\textwidth}{@{\extracolsep{\fill}}lcccc@{}}
\toprule
Setting & \shortstack{Fast-WAM\\RoboTwin} & \shortstack{Fast-WAM\\Multi-Route} & \shortstack{$\pi$-style VLA\\LIBERO} & \shortstack{Fast-WAM\\Real-World} \\
\midrule
Training trajectories & 27,225 & 2,000 & 1,712 & 1,000 \\
Effective batch & 1,024 & 1,024 & 256 & 256 \\
Training updates & 29,365 & 6,006 & 20,000 & 19,085 \\
Action dimension & 14 & 14 & 7 & 8 \\
Prediction horizon $H$ & 32 & 32 & 10 & 32 \\
Executed prefix $K$ & 24 & 24 & 5 & 16 \\
Peak learning rate & 1e-4 & 1e-4 & 5e-5 & 1e-4 \\
Warmup updates & 1,468 & 643 & 10,000 & 954 \\
Schedule after warmup & Cosine decay & Cosine decay & Constant & Cosine decay \\
Weight decay & 1e-2 & 1e-2 & 1e-10 & 1e-2 \\
EMA decay for evaluation & --- & --- & 0.999 & --- \\
\midrule
Primary training TPU & v5e-64 & v4-64 & v4-32 & v5e-64 \\
Deployment GPU & A100 & A100 & A100 & RTX 5090 \\
\bottomrule
\end{tabular*}
\end{center}
\begingroup\linespread{1.12}\selectfont\setlength{\parskip}{2pt}

\paperparagraph{Model initialization.}
Fast-WAM uses Wan2.2-TI2V-5B~\cite{wan} as its video backbone. We interpolate the backbone weights to initialize the DiT action expert~\cite{dit}, which has approximately one billion parameters. The VAE and UMT5-XXL~\cite{umt5} remain frozen. We assign unit weight to both the video prediction loss and the action loss. For the $\pi$-style VLA, we initialize the vision-language backbone with pretrained PaliGemma~\cite{paligemma} weights. The action expert follows the Gemma-300M configuration. We initialize it by interpolating the weights of Gemma's attention and feedforward layers~\cite{gemma}.

\paperparagraph{Optimization and precision.}
We train all models with AdamW~\cite{adamw} using $\beta_1=0.9$, $\beta_2=0.95$, and $\epsilon=10^{-8}$. We clip the global gradient norm to 1, train with mixed BF16 and FP32 precision, and deploy BF16 weights. At evaluation, Fast-WAM uses the checkpoint weights directly, while the $\pi$-style VLA uses an exponential moving average (EMA) of the weights.

\paperparagraph{Timing protocol.}
\tabref{tab:efficiency} reports the median time per parameter update once training reaches steady state. For inference, we report the mean latency of 10,000 calls at a batch size of one, excluding compilation and warmup. We benchmark the action expert and the full policy separately. For the expert benchmark, we compile the expert independently and supply precomputed conditioning keys and values. For the full policy, we use the native inference implementation, which includes both conditioning and action generation.

\par\endgroup
\clearpage

\subsection{Evaluation protocols}
\label{app:evaluation_timing}

\begin{center}
\captionof{table}{\textbf{Scope of closed-loop evaluation.}}
\label{tab:evaluation_protocols}
\small
\renewcommand{\arraystretch}{1.32}\setlength{\tabcolsep}{3pt}
\begin{tabular*}{\textwidth}{@{\extracolsep{\fill}}lllccr@{}}
\hline
Setting & Study & Evaluation scope & Tasks & Episodes/task & Total \\
\hline
RoboTwin & Methods & Clean + Randomized & 50 & 66 / 66 & 6,600 \\
RoboTwin & Integration steps & Clean + Randomized & 50 & 33 / 33 & 3,300 \\
RoboTwin & Convergence & Clean & 50 & 33 & 1,650 \\
RoboTwin & Multiple routes & Clean + Randomized & 5 & 66 / 66 & 660 \\
RoboTwin & Prefix interventions & Clean + Randomized & 5 & 20 / 20 & 200 \\
RoboTwin & Guidance and replanning & Clean + Randomized & 5 & 20 / 20 & 200 \\
\hline
LIBERO & Methods & Spatial + Object + Goal + Long & 10 & 100 / 50 / 50 / 100 & 3,000 \\
\hline
Real-World & Methods & Four Franka tasks & 4 & 50 & 200 \\
\hline
\end{tabular*}
\end{center}
\noindent\begin{minipage}{\textwidth}\small
LIBERO comprises 10 tasks per suite, for a total of 40 tasks. Episode counts are per evaluation condition and, for the multi-route experiments, per training seed.
\end{minipage}\par\smallskip

\begingroup\linespread{1.16}\selectfont\setlength{\parskip}{2pt}
\paperparagraph{RoboTwin.}
Within each domain, we evaluate all methods on the same initial scenes. The policy outputs absolute joint position targets and gripper commands for both arms. An episode ends when the robot satisfies the task's success criterion or reaches the control step limit. We use the benchmark defaults for both the success criteria and the step limits, which range from 400 to 1,700 steps across tasks. We report success rates separately for Clean and Randomized and average the two rates with equal weights.

To study the number of integration steps, we hold the FlowMatching weights fixed and vary $N\in\{1,2,4,8,10\}$ at inference. To assess convergence, we evaluate success in the Clean domain after 7,600, 15,000, 22,600, and 29,365 updates. The episode counts in \tabref{tab:evaluation_protocols} apply to $N<10$ in the first study and to the first three checkpoints in the second. For ten-step integration and the final checkpoint, we reuse results from the main comparison. We compute the validation Huber loss over the full predicted action chunk at one fixed window per held-out trajectory.

For the multi-route experiments, we first replay the actions common to the two expert routes. The policy begins closed-loop control at the branching state, where the routes diverge.

\paperparagraph{LIBERO.}
The standard evaluation set contains 50 fixed initial states per task. For each task in Spatial and Long, we use 50 additional initial states that do not overlap with the standard set. We compute success rates separately for each suite and give the four suites equal weight in the overall average. We use MuJoCo~\cite{mujoco} 3.3.2 and render images at $256\times256$ resolution. Each episode begins with 30 settling steps, after which the policy controls the robot without action ensembling. The control step limit is 400 for Spatial, Object, and Goal and 700 for Long. The benchmark environment determines success.

\paperparagraph{Real-world tasks.}
We resize each camera image to $224\times224$ and concatenate the two images horizontally, with the main camera view on the left and the wrist view on the right. The policy also receives the task instruction and the proprioceptive state, comprising seven measured joint angles and the gripper width. It outputs seven absolute joint position targets and a binary gripper command. We use synchronous inference and execute actions at 30\,Hz. After executing the first $K$ actions of a chunk, the controller obtains a new observation and requests the next prediction. Each trial has a 120-second limit starting when the controller accepts the task request. This excludes time spent resetting the robot and placing objects. We report the number of successful trials per task and the unweighted mean of the four task success rates.
\par\endgroup
\clearpage

%% file: sec/B_results.tex
\section{Additional experimental results}
\label{app:additional_results}
\subsection{Per-task simulation results}
\label{app:pertask_main_results}
Tables~\ref{tab:robotwin_pertask_clean} and~\ref{tab:robotwin_pertask_randomized} report per-task results for the two RoboTwin domains. For each task, we first average each method's success rate across domains and then compute the absolute difference between DirectAct and ten-step FlowMatching. The median absolute difference across the 50 tasks is 1.52 percentage points. Tables~\ref{tab:libero_pertask_spatial} and~\ref{tab:libero_pertask_goal} report results for the four LIBERO suites.
\par\medskip
\begingroup\centering
\captionof{table}{\textbf{Fast-WAM on RoboTwin Clean.} Entries show successful episodes out of total episodes. The last row reports the mean success rate (\%).}
\label{tab:robotwin_pertask_clean}
\fontsize{9}{10}\selectfont
\setlength{\tabcolsep}{2pt}
\renewcommand{\arraystretch}{1.015}
\begin{tabular*}{\textwidth}{@{\extracolsep{\fill}}lrrrr@{}}
\hline
Task & FlowMatching & DirectAct & MeanFlow & Endpoint FM \\
\hline
adjust bottle & \textbf{66/66} & \textbf{66/66} & 28/66 & \textbf{66/66} \\
beat block hammer & 60/66 & \textbf{64/66} & 31/66 & \underline{63/66} \\
blocks ranking rgb & \textbf{65/66} & \underline{64/66} & 60/66 & 62/66 \\
blocks ranking size & \underline{60/66} & \textbf{61/66} & 55/66 & 56/66 \\
click alarmclock & \textbf{66/66} & \textbf{66/66} & 62/66 & \textbf{66/66} \\
click bell & \textbf{66/66} & \textbf{66/66} & 65/66 & \textbf{66/66} \\
dump bin bigbin & \textbf{65/66} & \underline{63/66} & 54/66 & 57/66 \\
grab roller & \textbf{66/66} & \textbf{66/66} & \textbf{66/66} & \textbf{66/66} \\
handover block & \textbf{57/66} & \underline{55/66} & 10/66 & 48/66 \\
handover mic & \textbf{65/66} & \textbf{65/66} & 64/66 & 64/66 \\
hanging mug & 22/66 & 27/66 & \underline{31/66} & \textbf{36/66} \\
lift pot & \textbf{66/66} & \textbf{66/66} & 64/66 & \textbf{66/66} \\
move can pot & \underline{64/66} & \textbf{65/66} & \underline{64/66} & 61/66 \\
move pillbottle pad & \underline{65/66} & \textbf{66/66} & \underline{65/66} & 64/66 \\
move playingcard away & \textbf{66/66} & \textbf{66/66} & 59/66 & \textbf{66/66} \\
move stapler pad & \underline{55/66} & \textbf{60/66} & 48/66 & 43/66 \\
open laptop & \textbf{65/66} & \underline{64/66} & 47/66 & 63/66 \\
open microwave & 56/66 & \textbf{65/66} & 4/66 & \underline{58/66} \\
pick diverse bottles & 48/66 & 53/66 & \underline{55/66} & \textbf{56/66} \\
pick dual bottles & \textbf{63/66} & 53/66 & \underline{62/66} & 56/66 \\
place a2b left & \underline{62/66} & \textbf{65/66} & 48/66 & \underline{62/66} \\
place a2b right & \textbf{64/66} & \underline{62/66} & 50/66 & 61/66 \\
place bread basket & 61/66 & \textbf{65/66} & \underline{62/66} & 61/66 \\
place bread skillet & 62/66 & \textbf{64/66} & 62/66 & \underline{63/66} \\
place burger fries & 62/66 & \textbf{65/66} & 60/66 & \textbf{65/66} \\
place can basket & \underline{49/66} & 48/66 & 41/66 & \textbf{50/66} \\
place cans plasticbox & 64/66 & \underline{65/66} & 64/66 & \textbf{66/66} \\
place container plate & \underline{63/66} & \underline{63/66} & \textbf{66/66} & \underline{63/66} \\
place dual shoes & \textbf{58/66} & \underline{52/66} & 36/66 & \underline{52/66} \\
place empty cup & \textbf{66/66} & \textbf{66/66} & 65/66 & \textbf{66/66} \\
place fan & \underline{62/66} & \textbf{63/66} & 37/66 & 61/66 \\
place mouse pad & \textbf{59/66} & \underline{58/66} & 56/66 & 57/66 \\
place object basket & \textbf{62/66} & \underline{58/66} & 51/66 & 56/66 \\
place object scale & \underline{62/66} & \textbf{66/66} & 49/66 & \underline{62/66} \\
place object stand & 59/66 & \textbf{63/66} & \underline{61/66} & 59/66 \\
place phone stand & \underline{61/66} & 57/66 & \underline{61/66} & \textbf{64/66} \\
place shoe & \underline{61/66} & \underline{61/66} & 57/66 & \textbf{62/66} \\
press stapler & \textbf{63/66} & 61/66 & 50/66 & \textbf{63/66} \\
put bottles dustbin & \textbf{60/66} & \underline{59/66} & 55/66 & 56/66 \\
put object cabinet & \underline{59/66} & 55/66 & \textbf{60/66} & 56/66 \\
rotate qrcode & 56/66 & \underline{57/66} & 39/66 & \textbf{58/66} \\
scan object & \textbf{59/66} & 54/66 & \underline{58/66} & 56/66 \\
shake bottle & \textbf{66/66} & \textbf{66/66} & 64/66 & \textbf{66/66} \\
shake bottle horizontally & \textbf{66/66} & \textbf{66/66} & \textbf{66/66} & \textbf{66/66} \\
stack blocks three & \textbf{62/66} & \underline{61/66} & 40/66 & 56/66 \\
stack blocks two & \textbf{66/66} & \textbf{66/66} & 62/66 & 65/66 \\
stack bowls three & \textbf{56/66} & \textbf{56/66} & 54/66 & \textbf{56/66} \\
stack bowls two & \textbf{64/66} & 62/66 & \textbf{64/66} & 62/66 \\
stamp seal & \textbf{63/66} & \textbf{63/66} & 56/66 & 56/66 \\
turn switch & \textbf{47/66} & 34/66 & 29/66 & \underline{38/66} \\
\hline
Mean (\%) & \textbf{91.82} & \underline{91.58} & 79.30 & 89.91 \\
\hline
\end{tabular*}
\par\endgroup
\clearpage
\begingroup\centering
\captionof{table}{\textbf{Fast-WAM on RoboTwin Randomized.} Entries show successful episodes out of total episodes. The last row reports the mean success rate (\%).}
\label{tab:robotwin_pertask_randomized}
\fontsize{9}{10}\selectfont
\setlength{\tabcolsep}{2pt}
\renewcommand{\arraystretch}{1.09}
\begin{tabular*}{\textwidth}{@{\extracolsep{\fill}}lrrrr@{}}
\hline
Task & FlowMatching & DirectAct & MeanFlow & Endpoint FM \\
\hline
adjust bottle & \textbf{66/66} & \textbf{66/66} & 34/66 & \textbf{66/66} \\
beat block hammer & \textbf{62/66} & \textbf{62/66} & 34/66 & 60/66 \\
blocks ranking rgb & \textbf{66/66} & \underline{65/66} & 59/66 & 62/66 \\
blocks ranking size & \underline{59/66} & \textbf{62/66} & 49/66 & 53/66 \\
click alarmclock & \textbf{66/66} & \textbf{66/66} & 60/66 & \textbf{66/66} \\
click bell & \textbf{66/66} & \textbf{66/66} & 63/66 & \textbf{66/66} \\
dump bin bigbin & \underline{64/66} & \textbf{65/66} & 56/66 & 58/66 \\
grab roller & \textbf{65/66} & \textbf{65/66} & \textbf{65/66} & \textbf{65/66} \\
handover block & \textbf{57/66} & \underline{56/66} & 7/66 & 45/66 \\
handover mic & \textbf{66/66} & \underline{64/66} & 63/66 & 63/66 \\
hanging mug & 32/66 & 31/66 & \underline{35/66} & \textbf{38/66} \\
lift pot & \textbf{65/66} & \underline{64/66} & \underline{64/66} & 63/66 \\
move can pot & \textbf{64/66} & 58/66 & \underline{61/66} & 54/66 \\
move pillbottle pad & \underline{65/66} & 64/66 & \textbf{66/66} & \underline{65/66} \\
move playingcard away & \textbf{66/66} & \underline{65/66} & 58/66 & \underline{65/66} \\
move stapler pad & \underline{53/66} & \textbf{54/66} & 52/66 & 40/66 \\
open laptop & \textbf{65/66} & \textbf{65/66} & 52/66 & 64/66 \\
open microwave & 44/66 & \textbf{64/66} & 7/66 & \underline{54/66} \\
pick diverse bottles & \underline{48/66} & 45/66 & \textbf{51/66} & \underline{48/66} \\
pick dual bottles & \textbf{61/66} & 50/66 & 60/66 & \textbf{61/66} \\
place a2b left & \underline{63/66} & \underline{63/66} & 46/66 & \textbf{64/66} \\
place a2b right & \textbf{64/66} & 61/66 & 56/66 & \underline{63/66} \\
place bread basket & \textbf{62/66} & \underline{61/66} & 60/66 & 59/66 \\
place bread skillet & \textbf{61/66} & \underline{60/66} & \underline{60/66} & 58/66 \\
place burger fries & 62/66 & \underline{63/66} & \underline{63/66} & \textbf{66/66} \\
place can basket & \underline{47/66} & 38/66 & \textbf{50/66} & 45/66 \\
place cans plasticbox & \textbf{66/66} & \textbf{66/66} & 64/66 & 63/66 \\
place container plate & \textbf{66/66} & 65/66 & \textbf{66/66} & 64/66 \\
place dual shoes & \textbf{61/66} & \textbf{61/66} & 44/66 & 53/66 \\
place empty cup & \textbf{66/66} & \textbf{66/66} & \textbf{66/66} & 64/66 \\
place fan & \underline{58/66} & \textbf{63/66} & 30/66 & 57/66 \\
place mouse pad & \textbf{59/66} & \underline{58/66} & 53/66 & 53/66 \\
place object basket & 51/66 & \textbf{54/66} & \underline{52/66} & 50/66 \\
place object scale & \textbf{63/66} & \underline{62/66} & 52/66 & 60/66 \\
place object stand & \underline{62/66} & \textbf{64/66} & 58/66 & 60/66 \\
place phone stand & \textbf{65/66} & 62/66 & \underline{63/66} & 61/66 \\
place shoe & 63/66 & \textbf{65/66} & 58/66 & \underline{64/66} \\
press stapler & 60/66 & \underline{61/66} & 56/66 & \textbf{64/66} \\
put bottles dustbin & \textbf{46/66} & \textbf{46/66} & 44/66 & 35/66 \\
put object cabinet & \textbf{61/66} & \textbf{61/66} & 55/66 & 59/66 \\
rotate qrcode & \textbf{58/66} & \underline{56/66} & 42/66 & 54/66 \\
scan object & 56/66 & 58/66 & \textbf{59/66} & \textbf{59/66} \\
shake bottle & \textbf{66/66} & \textbf{66/66} & 61/66 & \textbf{66/66} \\
shake bottle horizontally & \textbf{66/66} & \textbf{66/66} & 64/66 & \textbf{66/66} \\
stack blocks three & \textbf{57/66} & \underline{55/66} & 34/66 & 54/66 \\
stack blocks two & 62/66 & \underline{64/66} & 52/66 & \textbf{65/66} \\
stack bowls three & \underline{53/66} & \underline{53/66} & 50/66 & \textbf{57/66} \\
stack bowls two & 62/66 & \textbf{65/66} & \underline{64/66} & 61/66 \\
stamp seal & \textbf{61/66} & 57/66 & 56/66 & \underline{59/66} \\
turn switch & \underline{46/66} & \textbf{49/66} & 32/66 & 41/66 \\
\hline
Mean (\%) & \textbf{90.70} & \underline{90.48} & 78.97 & 87.88 \\
\hline
\end{tabular*}
\par\endgroup
\clearpage
\begingroup\centering
\captionof{table}{\textbf{$\pi$-style VLA on LIBERO Spatial and Object.} Entries show successful episodes out of total episodes. Suite averages are success rates (\%).}
\label{tab:libero_pertask_spatial}
\small
\setlength{\tabcolsep}{2pt}
\renewcommand{\arraystretch}{1.12}
\begin{tabular*}{\textwidth}{@{\extracolsep{\fill}}>{\raggedright\arraybackslash}p{0.43\textwidth}rrrr@{}}
\hline
Task & FlowMatching & DirectAct & MeanFlow & Endpoint FM \\
\hline
\multicolumn{5}{l}{\textbf{Spatial}} \\
pick up the black bowl between the plate and the ramekin and place it on the plate & \textbf{91/100} & \underline{90/100} & 87/100 & \underline{90/100} \\\addlinespace[5pt]
pick up the black bowl next to the ramekin and place it on the plate & 91/100 & \underline{97/100} & 95/100 & \textbf{99/100} \\\addlinespace[5pt]
pick up the black bowl from table center and place it on the plate & 99/100 & \textbf{100/100} & \textbf{100/100} & \textbf{100/100} \\\addlinespace[5pt]
pick up the black bowl on the cookie box and place it on the plate & 96/100 & \textbf{98/100} & 95/100 & \textbf{98/100} \\\addlinespace[5pt]
pick up the black bowl in the top drawer of the wooden cabinet and place it on the plate & 91/100 & \underline{96/100} & \textbf{97/100} & 84/100 \\\addlinespace[5pt]
pick up the black bowl on the ramekin and place it on the plate & \underline{99/100} & \textbf{100/100} & 95/100 & 95/100 \\\addlinespace[5pt]
pick up the black bowl next to the cookie box and place it on the plate & 98/100 & \underline{99/100} & \underline{99/100} & \textbf{100/100} \\\addlinespace[5pt]
pick up the black bowl on the stove and place it on the plate & \textbf{100/100} & 98/100 & 99/100 & \textbf{100/100} \\\addlinespace[5pt]
pick up the black bowl next to the plate and place it on the plate & 91/100 & \textbf{93/100} & 90/100 & \textbf{93/100} \\\addlinespace[5pt]
pick up the black bowl on the wooden cabinet and place it on the plate & 95/100 & \textbf{100/100} & \underline{97/100} & 85/100 \\\addlinespace[5pt]
Spatial mean (\%) & 95.10 & \textbf{97.10} & \underline{95.40} & 94.40 \\
\hline
\multicolumn{5}{l}{\textbf{Object}} \\
pick up the alphabet soup and place it in the basket & \textbf{50/50} & \underline{49/50} & 48/50 & 48/50 \\\addlinespace[5pt]
pick up the cream cheese and place it in the basket & \textbf{50/50} & 49/50 & \textbf{50/50} & 49/50 \\\addlinespace[5pt]
pick up the salad dressing and place it in the basket & \underline{49/50} & 48/50 & \underline{49/50} & \textbf{50/50} \\\addlinespace[5pt]
pick up the bbq sauce and place it in the basket & \underline{48/50} & 47/50 & 46/50 & \textbf{50/50} \\\addlinespace[5pt]
pick up the ketchup and place it in the basket & \textbf{50/50} & 46/50 & \underline{48/50} & 38/50 \\\addlinespace[5pt]
pick up the tomato sauce and place it in the basket & \underline{49/50} & 46/50 & 46/50 & \textbf{50/50} \\\addlinespace[5pt]
pick up the butter and place it in the basket & \textbf{50/50} & 48/50 & \textbf{50/50} & 49/50 \\\addlinespace[5pt]
pick up the milk and place it in the basket & \underline{49/50} & 47/50 & \textbf{50/50} & 31/50 \\\addlinespace[5pt]
pick up the chocolate pudding and place it in the basket & \underline{48/50} & 46/50 & \textbf{50/50} & 47/50 \\\addlinespace[5pt]
pick up the orange juice and place it in the basket & 46/50 & \underline{49/50} & \underline{49/50} & \textbf{50/50} \\\addlinespace[5pt]
Object mean (\%) & \textbf{97.80} & 95.00 & \underline{97.20} & 92.40 \\
\hline
\end{tabular*}
\par\endgroup
\clearpage
\begingroup\centering
\captionof{table}{\textbf{$\pi$-style VLA on LIBERO Goal and Long.} Entries show successful episodes out of total episodes. We report mean success rates (\%) for each suite and across all four suites.}
\label{tab:libero_pertask_goal}
\small
\setlength{\tabcolsep}{2pt}
\renewcommand{\arraystretch}{1.06}
\begin{tabular*}{\textwidth}{@{\extracolsep{\fill}}>{\raggedright\arraybackslash}p{0.51\textwidth}rrrr@{}}
\hline
Task & FlowMatching & DirectAct & MeanFlow & Endpoint FM \\
\hline
\multicolumn{5}{l}{\textbf{Goal}} \\
open the middle drawer of the cabinet & 48/50 & \textbf{50/50} & \textbf{50/50} & \textbf{50/50} \\
put the bowl on the stove & \textbf{50/50} & 48/50 & 48/50 & \underline{49/50} \\
put the wine bottle on top of the cabinet & \underline{46/50} & 45/50 & \textbf{49/50} & 40/50 \\
open the top drawer and put the bowl inside & 47/50 & \textbf{50/50} & \underline{48/50} & 17/50 \\
put the bowl on top of the cabinet & 46/50 & \textbf{49/50} & \textbf{49/50} & 48/50 \\
push the plate to the front of the stove & 42/50 & \textbf{44/50} & \textbf{44/50} & 42/50 \\
put the cream cheese in the bowl & 46/50 & 46/50 & \underline{49/50} & \textbf{50/50} \\
turn on the stove & \textbf{50/50} & \textbf{50/50} & \textbf{50/50} & \textbf{50/50} \\
put the bowl on the plate & \textbf{50/50} & \textbf{50/50} & \textbf{50/50} & \textbf{50/50} \\
put the wine bottle on the rack & 44/50 & \textbf{47/50} & \underline{45/50} & 36/50 \\
Goal mean (\%) & 93.80 & \underline{95.80} & \textbf{96.40} & 86.40 \\
\hline
\multicolumn{5}{l}{\textbf{Long}} \\
put both the alphabet soup and the tomato sauce in the basket & \textbf{97/100} & 93/100 & \underline{94/100} & 91/100 \\
put both the cream cheese box and the butter in the basket & 93/100 & \textbf{97/100} & \underline{96/100} & 94/100 \\
turn on the stove and put the moka pot on it & 96/100 & \textbf{99/100} & 96/100 & \underline{97/100} \\
put the black bowl in the bottom drawer of the cabinet and close it & 95/100 & 89/100 & \underline{98/100} & \textbf{99/100} \\
put the white mug on the left plate and put the yellow and white mug on the right plate & \textbf{95/100} & 90/100 & 90/100 & \underline{92/100} \\
pick up the book and place it in the back compartment of the caddy & 73/100 & \textbf{95/100} & \underline{87/100} & 84/100 \\
put the white mug on the plate and put the chocolate pudding to the right of the plate & 80/100 & \textbf{82/100} & \underline{81/100} & 80/100 \\
put both the alphabet soup and the cream cheese box in the basket & 86/100 & \underline{93/100} & \textbf{97/100} & \underline{93/100} \\
put both moka pots on the stove & \textbf{75/100} & 60/100 & \underline{70/100} & 64/100 \\
put the yellow and white mug in the microwave and close it & 82/100 & \textbf{89/100} & \underline{87/100} & 81/100 \\
Long mean (\%) & 87.20 & \underline{88.70} & \textbf{89.60} & 87.50 \\
\hline
Four-suite mean (\%) & 93.48 & \underline{94.15} & \textbf{94.65} & 90.18 \\
\hline
\end{tabular*}
\par\endgroup
\begingroup\linespread{1.0}\selectfont
\subsection{Effect of regression loss}\label{app:loss}
\tabref{tab:regression_loss} compares closed-loop success rates when training DirectAct and Endpoint FM with mean squared error (MSE) or the Huber loss. Switching from MSE to Huber lowers DirectAct's mean success rate by 0.15 percentage points on RoboTwin and raises it by 0.02 points on LIBERO. For Endpoint FM, the same change raises the mean success rate by 1.48 points on RoboTwin and lowers it by 3.90 points on LIBERO.

\par\smallskip\begingroup\centering
\captionof{table}{\textbf{Closed-loop success rates (\%) by regression loss.} We average over two domains for RoboTwin and four suites for LIBERO.}
\label{tab:regression_loss}
\small\renewcommand{\arraystretch}{1.1}
\begin{tabular*}{.79\linewidth}{@{\extracolsep{\fill}}llrr@{}}
\toprule
Method & Loss & RoboTwin (\%) & LIBERO (\%)\\
\midrule
DirectAct & MSE & 91.18 & 94.13 \\
 & Huber & 91.03 & 94.15 \\
\midrule
Endpoint FM & MSE & 87.41 & 94.08 \\
 & Huber & 88.89 & 90.18 \\
\bottomrule
\end{tabular*}
\par\endgroup
\par\smallskip
\endgroup
\par\noindent
\begin{minipage}{\textwidth}
\subsection{Learning dynamics on RoboTwin}
\label{app:integration_steps}

\begingroup
\centering
\captionof{table}{\textbf{Fast-WAM success rates (\%) on RoboTwin Clean at different training checkpoints.} DirectAct and Endpoint FM use the Huber loss.}
\label{tab:robotwin_learning_results}
\small\renewcommand{\arraystretch}{1.1}
\setlength{\tabcolsep}{2pt}
\begin{tabular*}{\textwidth}{@{\extracolsep{\fill}}crrrrr@{}}
\hline
\shortstack{Training\\updates} & \shortstack{Episodes\\per task} & FlowMatching & DirectAct & MeanFlow & Endpoint FM \\
\hline
7,600 & 33 & 68.79 & \textbf{72.79} & 16.30 & \underline{71.64} \\
15,000 & 33 & \underline{83.52} & \textbf{88.24} & 53.33 & 80.73 \\
22,600 & 33 & \underline{91.27} & \textbf{91.33} & 68.91 & 87.03 \\
29,365 & 66 & \textbf{91.82} & \underline{91.58} & 79.30 & 89.91 \\
\hline
\end{tabular*}
\par
\endgroup
\end{minipage}
\par

%% file: sec/C_analysis.tex
\clearpage
\onecolumn
\section{Analysis of multi-route demonstrations}
\label{app:multi_route}
\subsection{Controlled data construction}
\label{app:construction}
\begingroup\linespread{1.15}\selectfont\setlength{\parskip}{4pt}
\paperparagraph{Assignment of routes to scenes.}
We construct the five training recipes in \tabref{tab:recipes} separately for each task in the Clean and Randomized domains. Recipes 1--3 each use 200 scenes per domain, with 0, 50, and 100 scenes assigned to route B, respectively. Recipes 4 and 5 share the same 100 scenes per domain, with two demonstrations per scene. Under Recipe 4, we demonstrate both A and B in each scene. Under Recipe 5, we demonstrate A twice in half of the scenes and B twice in the other half.

\paperparagraph{Replay of averaged actions.}
We select one scene per task and replay each expert route and the stepwise mean of the two routes, holding the instruction and branching state fixed. To compute the mean, we align demonstrations by control step and hold the last command of the shorter demonstration until the longer one ends. At each step, we average the joint and gripper commands elementwise. \tabref{tab:route_types} reports the outcomes. \figref{fig:stack_expert_replay} contrasts the block-stacking and bottle-placement tasks.

\begin{center}
\captionof{table}{\textbf{Expert routes and outcomes of replaying averaged actions.} Both expert routes succeed in the selected scene for each task. For detours and waypoints, left and right are defined relative to the direction from the object's starting position to the goal.}
\label{tab:route_types}
\small
\renewcommand{\arraystretch}{1.47}
\begin{tabular*}{\textwidth}{@{\extracolsep{\fill}}lllc@{}}
\toprule
Task & Expert route A & Expert route B & Mean action \\
\midrule
Cans in box & Pass left of obstacle & Pass right of obstacle & Failure \\
Bread in basket & Left hand places first & Right hand places first & Failure \\
Block stacking & Left hand grasps green block & Right hand grasps green block & Failure \\
Color block ordering & Place red, green, blue & Place blue, green, red & Failure \\
Bottle on pad & Via left waypoint & Via right waypoint & Success \\
\bottomrule
\end{tabular*}
\end{center}

\begin{center}
\newcommand{\stackview}[2]{\raisebox{-.5\height}{\includegraphics[viewport=40 120 320 360,clip,width=.146\linewidth]{figures/stack-#1-#2.jpg}}}
\newcommand{\pillview}[2]{\raisebox{-.5\height}{\includegraphics[viewport=0 204 182 360,clip,width=.146\linewidth]{figures/pill-#1-#2.jpg}}}
\small
\setlength{\tabcolsep}{1.2pt}
\newcommand{\taskrow}[2]{#1 &\stackview{#2}{0}&\stackview{#2}{1}&\stackview{#2}{2}}
\begin{tabular}{@{}lccc@{\hspace{9pt}}ccc@{}}
&\multicolumn{3}{c}{\textbf{(a) Block stacking}} &\multicolumn{3}{c}{\textbf{(b) Bottle on pad}}\\[4pt]
& Branch point & Grasp & Final state & \multicolumn{3}{c}{Replay of averaged actions} \\[3pt]
\taskrow{Route A}{a} & \pillview{mean}{0} & \pillview{mean}{1} & \pillview{mean}{2}\\[3pt]
\taskrow{Route B}{b} & \multicolumn{3}{c}{}\\[3pt]
\taskrow{Mean}{mean} & \multicolumn{3}{c@{}}{\raisebox{-29pt}[0pt][0pt]{\includegraphics[width=.446\linewidth]{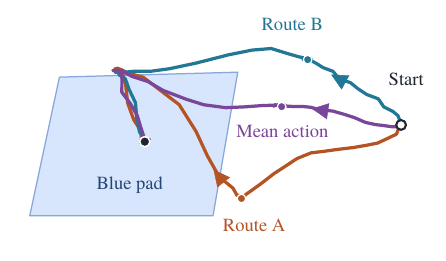}}}
\end{tabular}
\par\vspace{5pt}
\captionof{figure}{\textbf{Open-loop replay of expert and averaged actions.} (a) The two routes use different arms to grasp the green block. With averaged actions, neither gripper grasps the block. (b) We track the center of the brown region at the base of the bottle in each frame of the main camera view to recover the three trajectories in the image plane. Colored dots mark the control step shown in the middle frame above. All three replays place the bottle on the blue pad.}
\label{fig:stack_expert_replay}
\end{center}
\par\endgroup
\clearpage
\subsection{Per-task results}
\label{app:multi_tasks}
\tabref{tab:supp_task_results} shows how the assignment of routes to scenes affects individual tasks. We report success rates for all five training recipes separately in the Clean and Randomized domains. Tables~\ref{tab:main_training_configuration} and~\ref{tab:evaluation_protocols} give training configurations and episode counts, respectively.
{\begin{center}
\captionof{table}{\textbf{Per-task success (\%) by training recipe.} We report means $\pm$ standard deviations across three training seeds.}
\label{tab:supp_task_results}
\fontsize{9}{9.15}\selectfont
\setlength{\tabcolsep}{3pt}
\begin{tabular*}{.985\linewidth}{@{\extracolsep{\fill}}clcccc@{}}
\toprule
\multicolumn{6}{c}{\textbf{Clean}} \\
Recipe & Task & FlowMatching & DirectAct & MeanFlow & Endpoint FM \\
\midrule
1 & Cans in box & \textbf{100.00} ± 0.00 & \underline{99.49} ± 0.87 & 87.37 ± 10.09 & 98.48 ± 2.62 \\
 & Bread in basket & \underline{94.95} ± 0.87 & \textbf{95.96} ± 0.87 & 85.35 ± 9.74 & 94.44 ± 1.75 \\
 & Block stacking & \textbf{100.00} ± 0.00 & \textbf{100.00} ± 0.00 & \textbf{100.00} ± 0.00 & 99.49 ± 0.87 \\
 & Color block ordering & \underline{85.35} ± 10.31 & \textbf{98.99} ± 0.87 & 59.09 ± 21.37 & 72.73 ± 6.60 \\
 & Bottle on pad & 94.95 ± 6.12 & \textbf{98.48} ± 0.00 & 87.37 ± 9.74 & \underline{95.96} ± 1.75 \\
\noalign{\vskip 1pt}\hline\noalign{\vskip 1pt}2 & Cans in box & 86.36 ± 3.03 & \textbf{90.40} ± 1.75 & 67.68 ± 7.63 & \underline{88.89} ± 7.16 \\
 & Bread in basket & 93.43 ± 1.75 & \textbf{97.98} ± 0.87 & 81.31 ± 3.15 & \underline{96.46} ± 2.31 \\
 & Block stacking & \textbf{99.49} ± 0.87 & \underline{97.98} ± 2.31 & 96.46 ± 6.12 & 22.73 ± 26.24 \\
 & Color block ordering & \underline{82.32} ± 9.86 & \textbf{91.41} ± 3.81 & 59.60 ± 4.63 & 64.14 ± 4.63 \\
 & Bottle on pad & \underline{96.97} ± 4.01 & \textbf{98.48} ± 1.52 & 79.80 ± 18.08 & 95.45 ± 1.52 \\
\noalign{\vskip 1pt}\hline\noalign{\vskip 1pt}3 & Cans in box & \underline{83.33} ± 4.01 & 78.79 ± 4.01 & \textbf{85.86} ± 5.74 & 76.26 ± 8.75 \\
 & Bread in basket & \textbf{97.98} ± 1.75 & \underline{95.45} ± 4.01 & 86.87 ± 8.34 & 94.44 ± 2.31 \\
 & Block stacking & \textbf{100.00} ± 0.00 & \underline{96.46} ± 4.87 & 78.28 ± 37.62 & 43.43 ± 36.41 \\
 & Color block ordering & \underline{79.29} ± 3.15 & \textbf{81.31} ± 5.32 & 47.98 ± 8.34 & 61.11 ± 20.18 \\
 & Bottle on pad & \textbf{99.49} ± 0.87 & \underline{96.97} ± 1.52 & 94.95 ± 2.31 & 94.95 ± 0.87 \\
\noalign{\vskip 1pt}\hline\noalign{\vskip 1pt}4 & Cans in box & \textbf{95.45} ± 2.62 & 76.26 ± 8.34 & \underline{84.34} ± 10.31 & 60.61 ± 2.62 \\
 & Bread in basket & \textbf{95.45} ± 1.52 & \textbf{95.45} ± 4.55 & 85.35 ± 8.62 & 86.87 ± 3.50 \\
 & Block stacking & \underline{98.99} ± 1.75 & 44.44 ± 11.47 & \textbf{100.00} ± 0.00 & 34.34 ± 33.41 \\
 & Color block ordering & \textbf{86.36} ± 7.87 & \underline{62.12} ± 4.01 & 21.21 ± 12.03 & 27.27 ± 9.46 \\
 & Bottle on pad & \textbf{95.96} ± 0.87 & \textbf{95.96} ± 0.87 & 88.38 ± 5.32 & 79.80 ± 19.48 \\
\noalign{\vskip 1pt}\hline\noalign{\vskip 1pt}5 & Cans in box & 73.23 ± 4.63 & \textbf{81.82} ± 5.46 & 58.59 ± 6.12 & \underline{77.27} ± 0.00 \\
 & Bread in basket & \underline{95.96} ± 0.87 & \textbf{97.47} ± 1.75 & 78.79 ± 11.83 & 92.42 ± 1.52 \\
 & Block stacking & \textbf{98.99} ± 1.75 & \underline{95.96} ± 3.81 & 83.33 ± 28.87 & 18.69 ± 9.86 \\
 & Color block ordering & \textbf{79.29} ± 7.47 & \underline{66.67} ± 9.46 & 3.54 ± 3.15 & 48.99 ± 9.26 \\
 & Bottle on pad & \textbf{93.94} ± 2.62 & \underline{92.42} ± 3.03 & 79.80 ± 9.74 & 91.92 ± 3.81 \\
\midrule
\multicolumn{6}{c}{\textbf{Rand.}} \\
Recipe & Task & FlowMatching & DirectAct & MeanFlow & Endpoint FM \\
\midrule
1 & Cans in box & \textbf{99.49} ± 0.87 & 97.98 ± 0.87 & 83.33 ± 10.50 & \underline{98.48} ± 1.52 \\
 & Bread in basket & \underline{95.96} ± 0.87 & \textbf{96.46} ± 0.87 & 88.38 ± 7.63 & 94.44 ± 1.75 \\
 & Block stacking & \textbf{99.49} ± 0.87 & \textbf{99.49} ± 0.87 & \textbf{99.49} ± 0.87 & 97.98 ± 2.31 \\
 & Color block ordering & \underline{73.23} ± 6.83 & \textbf{85.86} ± 9.26 & 42.93 ± 19.54 & 56.06 ± 4.01 \\
 & Bottle on pad & \underline{93.43} ± 4.87 & \textbf{96.46} ± 1.75 & 83.33 ± 12.40 & 91.41 ± 2.31 \\
\noalign{\vskip 1pt}\hline\noalign{\vskip 1pt}2 & Cans in box & 89.90 ± 1.75 & \textbf{94.44} ± 1.75 & 66.16 ± 1.75 & \underline{90.91} ± 1.52 \\
 & Bread in basket & \underline{95.96} ± 0.87 & \textbf{97.47} ± 1.75 & 83.84 ± 3.81 & 93.43 ± 0.87 \\
 & Block stacking & \underline{99.49} ± 0.87 & \textbf{100.00} ± 0.00 & 98.48 ± 2.62 & 79.29 ± 14.87 \\
 & Color block ordering & \underline{69.70} ± 6.60 & \textbf{79.29} ± 0.87 & 38.38 ± 9.13 & 52.53 ± 8.34 \\
 & Bottle on pad & \textbf{97.47} ± 0.87 & \underline{94.44} ± 3.15 & 77.78 ± 17.56 & \underline{94.44} ± 1.75 \\
\noalign{\vskip 1pt}\hline\noalign{\vskip 1pt}3 & Cans in box & 80.30 ± 4.01 & \underline{82.32} ± 12.62 & \textbf{87.37} ± 8.34 & 71.21 ± 1.52 \\
 & Bread in basket & \textbf{92.93} ± 2.31 & \underline{91.41} ± 1.75 & 86.87 ± 2.31 & 89.39 ± 2.62 \\
 & Block stacking & \textbf{98.99} ± 0.87 & \underline{97.98} ± 0.87 & 77.78 ± 38.49 & 53.54 ± 19.72 \\
 & Color block ordering & \underline{61.11} ± 15.33 & \textbf{64.65} ± 7.78 & 36.87 ± 13.24 & 50.51 ± 11.37 \\
 & Bottle on pad & \textbf{98.99} ± 0.87 & \underline{95.96} ± 2.31 & 93.43 ± 2.31 & 90.91 ± 6.60 \\
\noalign{\vskip 1pt}\hline\noalign{\vskip 1pt}4 & Cans in box & \textbf{93.43} ± 1.75 & 76.26 ± 16.62 & \underline{80.30} ± 6.94 & 66.16 ± 0.87 \\
 & Bread in basket & \textbf{90.91} ± 2.62 & \underline{90.40} ± 4.63 & 89.39 ± 4.01 & 85.86 ± 3.15 \\
 & Block stacking & \underline{97.98} ± 2.31 & 76.26 ± 18.08 & \textbf{99.49} ± 0.87 & 42.42 ± 37.70 \\
 & Color block ordering & \textbf{60.61} ± 5.46 & \underline{49.49} ± 1.75 & 20.71 ± 4.37 & 16.16 ± 3.50 \\
 & Bottle on pad & \textbf{90.40} ± 3.50 & 85.86 ± 6.31 & \underline{86.87} ± 3.81 & 71.72 ± 3.81 \\
\noalign{\vskip 1pt}\hline\noalign{\vskip 1pt}5 & Cans in box & \underline{77.27} ± 5.25 & \textbf{80.30} ± 4.01 & 68.69 ± 9.74 & 75.25 ± 9.74 \\
 & Bread in basket & 91.41 ± 3.15 & \textbf{94.95} ± 0.87 & 83.33 ± 6.94 & \underline{92.42} ± 4.01 \\
 & Block stacking & \textbf{98.48} ± 0.00 & \underline{95.96} ± 3.81 & 86.87 ± 14.95 & 35.35 ± 7.47 \\
 & Color block ordering & \underline{48.48} ± 9.22 & \textbf{50.51} ± 2.31 & 2.02 ± 0.87 & 34.34 ± 7.00 \\
 & Bottle on pad & \textbf{91.92} ± 0.87 & \underline{85.35} ± 4.87 & 79.29 ± 5.74 & 74.24 ± 1.52 \\
\bottomrule
\end{tabular*}
\end{center}}
\newpage
\subsection{Initial action distributions}
\label{app:distances}
\begingroup
\setlength{\abovedisplayskip}{4pt}\setlength{\belowdisplayskip}{4pt}
\paperparagraph{Prefix distances.} Starting from a common branching state, we take the first 24 normalized actions from the policy and each of the two expert routes. We flatten each sequence into a vector, denoted by $P$ for the policy and by $A$ and $B$ for the two routes. Let $M=(A+B)/2$ and $D=\|A-B\|_2$. We define the midpoint distance $\rho$ and the nearest-expert distance $\eta$ as
\begin{equation}
\rho=\frac{\|P-M\|_2}{D},\qquad
\eta=\frac{\min\{\|P-A\|_2,\|P-B\|_2\}}{D}.
\end{equation}
If the policy prefix coincides with either expert prefix, then $\rho=0.5$ and $\eta=0$. A value of $\rho=0.5$ alone does not imply a match to either expert prefix. Both distances can exceed 1.
\paperparagraph{Neighborhoods.} We classify a prefix as close to the midpoint if $\rho\leq0.25$ and close to an expert if $\eta\leq0.25$. Each expert prefix lies 0.5 normalized units from the midpoint. At a radius of 0.25, the midpoint neighborhood is therefore tangent to each expert neighborhood.
\par\endgroup
\par\medskip
\noindent\begin{minipage}{\linewidth}
\centering
\includegraphics[width=.94\linewidth]{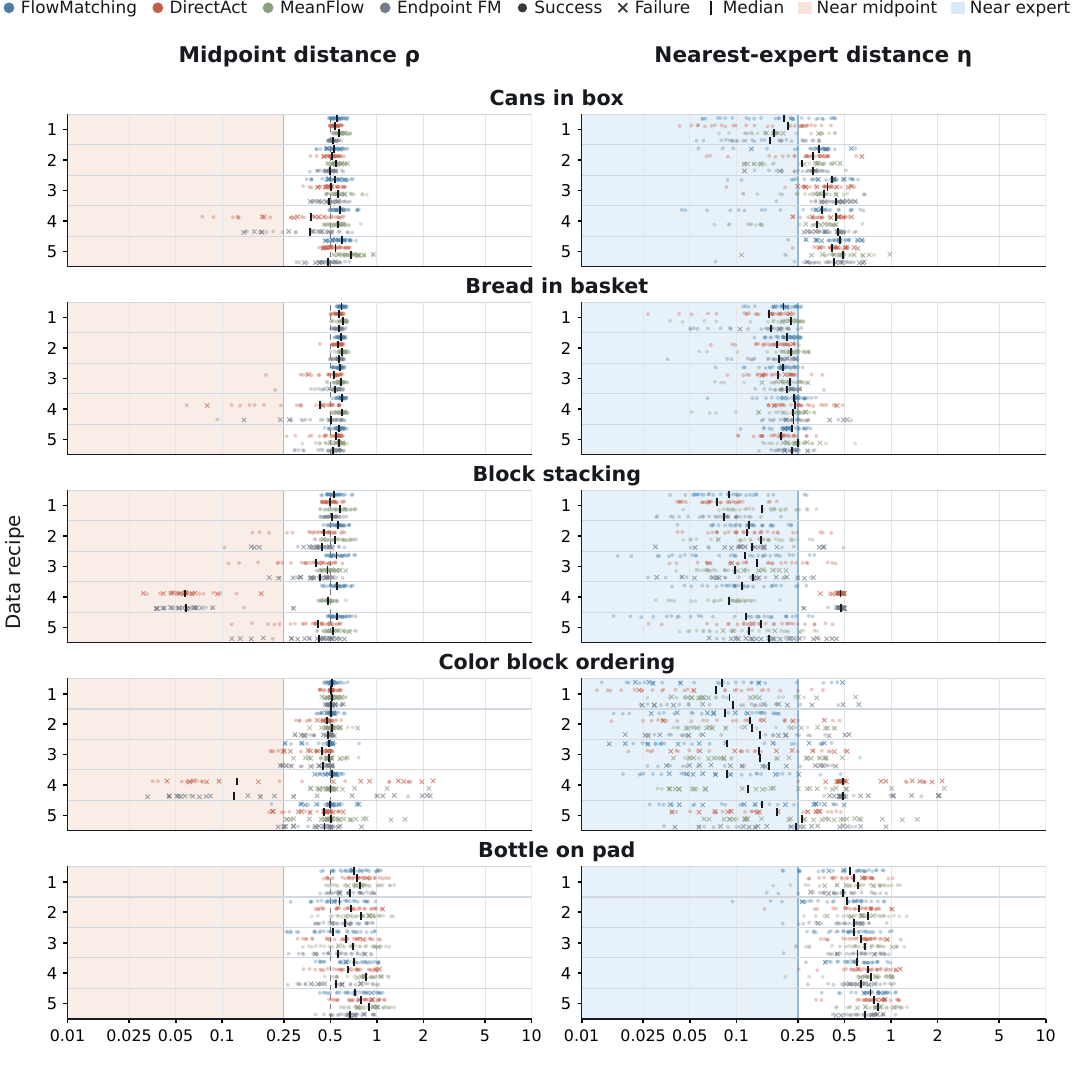}
\captionof{figure}{\textbf{Action prefix distributions across five tasks.} We pool Clean and Randomized trials and sample 30 episodes per group, stratified by domain, training seed, and outcome. Both columns show the same episodes on logarithmic horizontal axes. Black ticks mark medians computed over all trials in each group. Dashed lines in the left column mark $\rho=0.5$.}
\label{fig:all_distances}
\end{minipage}
\newpage
\subsection{Action prefix interventions}\label{app:intervention}
\begingroup\linespread{1.15}\selectfont\setlength{\parskip}{4pt}
\noindent For each of the five tasks, we select 20 scenes from each of the Clean and Randomized domains. We use the same 200 scenes across Recipes 3--5, four methods, and three training seeds. Starting from the branching state, we execute the first 24 actions of route A, those of route B, or their elementwise mean. The policy then observes the resulting state and takes over in closed loop. The three interventions account for 21,600 episodes in total. For the unassisted baselines in Tables~\ref{tab:prefix} and~\ref{tab:prefix_tasks}, we use trials from the original evaluation matched by scene and training seed.

\begin{center}
\captionof{table}{\textbf{Per-task closed-loop success rates (\%) under action prefix interventions.} Orig., Exp., and Mid. follow \tabref{tab:prefix}. Bold indicates the best result for each task and condition.}
\label{tab:prefix_tasks}

\fontsize{8.5}{10.1}\selectfont\setlength{\tabcolsep}{1.1pt}\renewcommand{\arraystretch}{1.35}
\begin{tabular*}{\linewidth}{@{\extracolsep{\fill}}cl*{12}{r}@{}}
\toprule
&&\multicolumn{3}{c}{FlowMatching}&\multicolumn{3}{c}{DirectAct}&\multicolumn{3}{c}{MeanFlow}&\multicolumn{3}{c}{Endpoint FM}\\
\cmidrule(lr){3-5}\cmidrule(lr){6-8}\cmidrule(lr){9-11}\cmidrule(lr){12-14}
Recipe & Task & Orig. & Exp. & Mid. & Orig. & Exp. & Mid. & Orig. & Exp. & Mid. & Orig. & Exp. & Mid.\\
\midrule
3 & Cans in box & \textbf{85.83} & \textbf{97.50} & 60.83 & 82.50 & 96.67 & \textbf{75.00} & \textbf{85.83} & 86.25 & 48.33 & 74.17 & 91.25 & 54.17 \\
 & Bread in basket & \textbf{94.17} & \textbf{96.25} & \textbf{83.33} & 92.50 & 94.58 & 66.67 & 84.17 & 91.25 & 74.17 & 90.83 & 90.83 & 69.17 \\
 & Block stacking & \textbf{98.33} & \textbf{98.75} & 93.33 & 94.17 & \textbf{98.75} & 88.33 & 78.33 & 90.42 & \textbf{100.00} & 43.33 & 86.25 & 47.50 \\
 & Color block ordering & 65.83 & 71.67 & 64.17 & \textbf{77.50} & \textbf{92.08} & \textbf{71.67} & 51.67 & 55.00 & 41.67 & 54.17 & 62.08 & 45.00 \\
 & Bottle on pad & \textbf{98.33} & \textbf{97.50} & \textbf{97.50} & 95.00 & 95.00 & 95.83 & 92.50 & 92.50 & 89.17 & 97.50 & 94.17 & 94.17 \\
\midrule
4 & Cans in box & \textbf{93.33} & \textbf{97.92} & 67.50 & 71.67 & 92.50 & \textbf{77.50} & 80.83 & 83.33 & 69.17 & 61.67 & 88.75 & 60.83 \\
 & Bread in basket & 90.00 & 94.58 & \textbf{73.33} & \textbf{90.83} & \textbf{97.50} & 56.67 & 84.17 & 86.67 & 68.33 & 82.50 & 90.00 & 44.17 \\
 & Block stacking & 97.50 & \textbf{98.75} & 97.50 & 62.50 & 97.92 & 56.67 & \textbf{100.00} & 96.67 & \textbf{100.00} & 37.50 & 82.08 & 43.33 \\
 & Color block ordering & \textbf{74.17} & 76.67 & \textbf{64.17} & 55.00 & \textbf{80.83} & 61.67 & 20.00 & 36.25 & 15.83 & 18.33 & 38.33 & 27.50 \\
 & Bottle on pad & \textbf{91.67} & \textbf{92.92} & \textbf{93.33} & 90.00 & 88.33 & 86.67 & \textbf{91.67} & 91.67 & 89.17 & 75.83 & 76.67 & 72.50 \\
\midrule
5 & Cans in box & 76.67 & \textbf{97.92} & \textbf{60.00} & \textbf{87.50} & 97.50 & 46.67 & 63.33 & 70.83 & 55.83 & 77.50 & 92.92 & 59.17 \\
 & Bread in basket & 90.00 & 95.00 & 69.17 & \textbf{94.17} & \textbf{97.92} & \textbf{75.00} & 80.00 & 82.08 & 54.17 & 90.83 & 92.92 & 64.17 \\
 & Block stacking & \textbf{97.50} & \textbf{99.17} & 94.17 & 94.17 & 98.75 & 90.83 & 85.00 & 80.42 & \textbf{97.50} & 20.83 & 80.00 & 6.67 \\
 & Color block ordering & \textbf{68.33} & 69.58 & 55.83 & 66.67 & \textbf{77.92} & \textbf{56.67} & 1.67 & 14.17 & 8.33 & 48.33 & 46.67 & 31.67 \\
 & Bottle on pad & \textbf{90.83} & \textbf{90.83} & \textbf{92.50} & 86.67 & 88.75 & 90.00 & 81.67 & 78.33 & 78.33 & 90.00 & 83.33 & 87.50 \\
\bottomrule
\end{tabular*}
\end{center}

\paperparagraph{Expert prefixes.} In the block-stacking task under Recipe 4, expert guidance raises DirectAct's success rate from 62.50\% to 97.92\%, narrowing the gap to ten-step FlowMatching from 35.00 to 0.83 percentage points. Endpoint FM improves from 37.50\% to 82.08\% with the same guidance. In the bottle-placement task, DirectAct already succeeds in 90.00\% of unassisted trials, and expert guidance yields no further improvement.

\paperparagraph{Averaged prefixes and subsequent control.} In \figref[(a)]{fig:stack_expert_replay}, replaying averaged actions throughout the episode results in a failed grasp. When we replace only the first 24 actions with averaged actions in the block-stacking task under Recipe 4, FlowMatching and MeanFlow achieve success rates of 97.50\% and 100.00\%, respectively, matching their unassisted performance. In the bread-placement task, the same intervention lowers success from 90.00\% to 73.33\% for FlowMatching and from 84.17\% to 68.33\% for MeanFlow.
\par\endgroup
\clearpage
\begingroup\linespread{1.00}\selectfont\setlength{\parskip}{4pt}
\subsection{Expert guidance and early replanning}\label{app:guidance}
We vary the duration of expert guidance using the same scenes as in \appendixref{app:intervention}. We first execute 3, 6, 12, or 24 actions from expert route A or B. The policy then receives a fresh observation, takes control, and replans every 24 steps thereafter.

\begin{center}
\includegraphics[width=.99\linewidth]{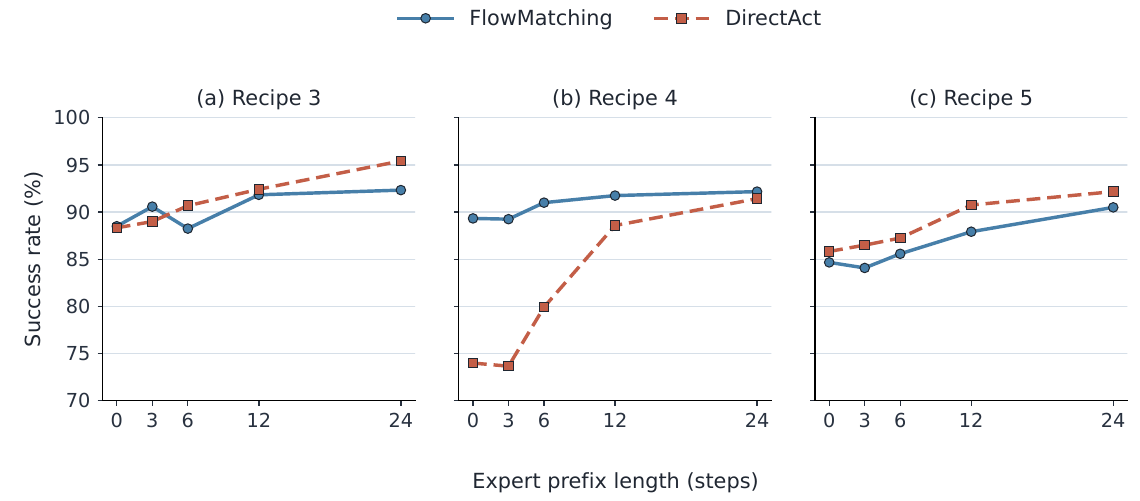}
\captionof{figure}{\textbf{Closed-loop success versus expert prefix length.} Zero denotes unassisted execution. Results with expert guidance are averaged over routes A and B.}
\label{fig:guide}
\end{center}

Across all three training recipes, DirectAct's success rate generally increases with the length of the expert prefix (\figref{fig:guide}). With 12 expert actions, DirectAct achieves 92.42\% success under Recipe 3 and 90.75\% under Recipe 5, exceeding ten-step FlowMatching under the same guidance in both cases. Under Recipe 4, the gap between the two methods narrows from 15.33 percentage points without guidance to 3.17 points with 12 expert actions.

\begin{center}
\captionof{table}{\textbf{Closed-loop success rates (\%) by first replanning step.} Pol. and Exp. denote policy and expert prefixes, respectively. $\Delta$ is the gain from expert guidance in percentage points.}
\label{tab:replanning}
\small\renewcommand{\arraystretch}{1.24}\setlength{\tabcolsep}{3.4pt}
\begin{tabular*}{.99\linewidth}{@{\extracolsep{\fill}}cl*{9}{r}@{}}
\toprule
&&\multicolumn{3}{c}{6 steps}&\multicolumn{3}{c}{12 steps}&\multicolumn{3}{c}{24 steps}\\
\cmidrule(lr){3-5}\cmidrule(lr){6-8}\cmidrule(lr){9-11}
Recipe & Method & Pol. & Exp. & $\Delta$ & Pol. & Exp. & $\Delta$ & Pol. & Exp. & $\Delta$\\
\midrule
3 & FlowMatching & 91.17 & 88.25 & $-2.92$ & 91.00 & 91.83 & $+0.83$ & 88.50 & 92.33 & $+3.83$ \\
 & DirectAct & 91.50 & 90.67 & $-0.83$ & 93.33 & 92.42 & $-0.92$ & 88.33 & 95.42 & $+7.08$ \\
\midrule
4 & FlowMatching & 90.17 & 91.00 & $+0.83$ & 91.50 & 91.75 & $+0.25$ & 89.33 & 92.17 & $+2.83$ \\
 & DirectAct & 80.00 & 79.92 & $-0.08$ & 79.17 & 88.58 & $+9.42$ & 74.00 & 91.42 & $+17.42$ \\
\midrule
5 & FlowMatching & 87.83 & 85.58 & $-2.25$ & 89.00 & 87.92 & $-1.08$ & 84.67 & 90.50 & $+5.83$ \\
 & DirectAct & 89.00 & 87.25 & $-1.75$ & 90.00 & 90.75 & $+0.75$ & 85.83 & 92.17 & $+6.33$ \\
\bottomrule
\end{tabular*}
\end{center}

To distinguish the effect of expert guidance from that of replanning earlier, we compare policy and expert prefixes while holding the first replanning step fixed (\tabref{tab:replanning}). When DirectAct generates its own prefix, moving the first replan from step 24 to step 12 increases its success rate by more than 4 percentage points under each of the three recipes. The additional benefit of expert guidance depends on the distribution of demonstrations and the length of the prefix. Under Recipe 4, replacing DirectAct's first six actions with expert actions has little effect. The gain rises to 9.42 percentage points with 12 expert actions and 17.42 points with 24. Under Recipes 3 and 5, the change with 12 expert actions is less than 1 percentage point.
\par\endgroup

%% file: sec/D_real_world.tex
\clearpage
\onecolumn
\captionsetup[figure]{skip=2pt,width=.965\linewidth}
\section{Real-world task execution sequences}
\label{app:real_world_sequences}
\noindent Each pair shows FlowMatching on the left and DirectAct on the right. Frames run from left to right and then from top to bottom within each sequence. Timestamps are relative to the start of each trial.
\subsection{Successful executions}
\label{app:real_world_successes}
\noindent\begin{minipage}{\linewidth}
\centering
\includegraphics[width=.94\linewidth]{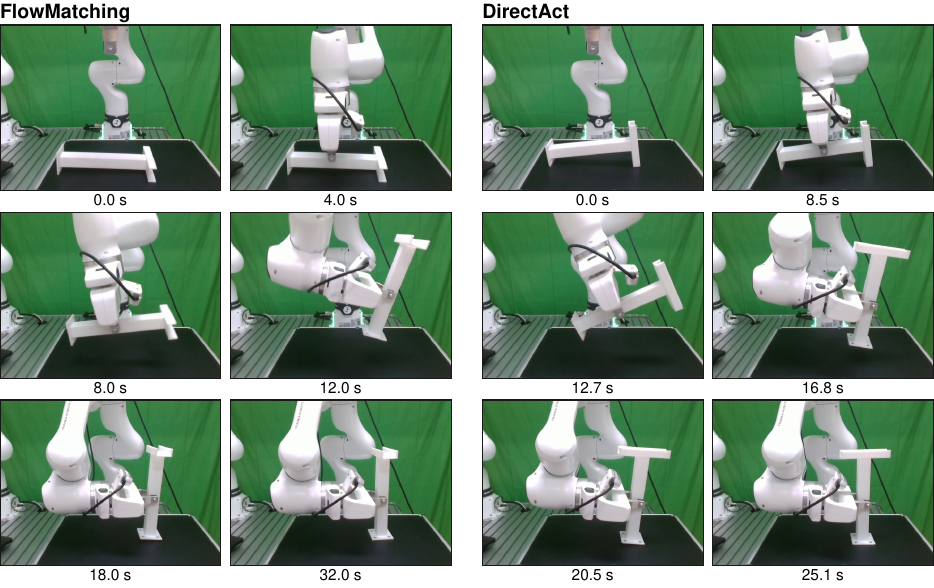}
\captionof{figure}{\textbf{Successful bracket flipping.}}
\label{fig:franka_bracket_success}
\end{minipage}\par
\par\vspace{6pt}
\noindent\begin{minipage}{\linewidth}
\centering
\includegraphics[width=.94\linewidth]{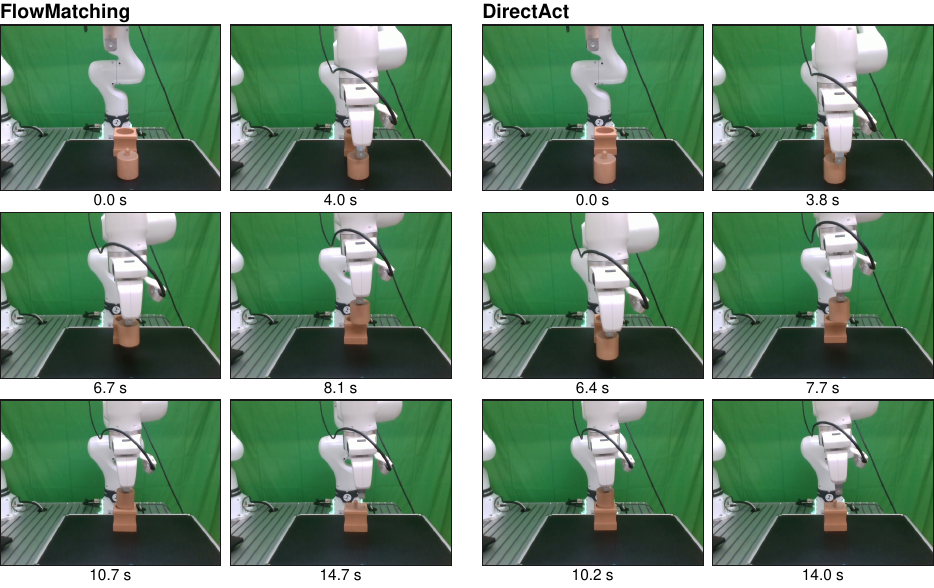}
\captionof{figure}{\textbf{Successful cylinder insertion.}}
\label{fig:franka_insert_success}
\end{minipage}\par
\clearpage
\noindent\begin{minipage}{\linewidth}
\centering
\includegraphics[width=.94\linewidth]{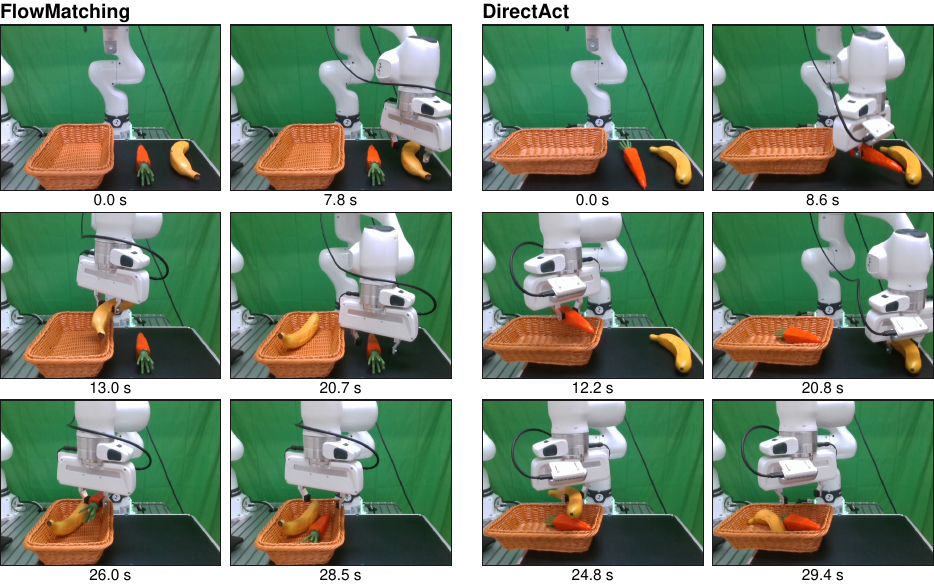}
\captionof{figure}{\textbf{Successful basket loading.}}
\label{fig:franka_produce_success}
\end{minipage}\par
\par\vspace{6pt}
\noindent\begin{minipage}{\linewidth}
\centering
\includegraphics[width=.94\linewidth]{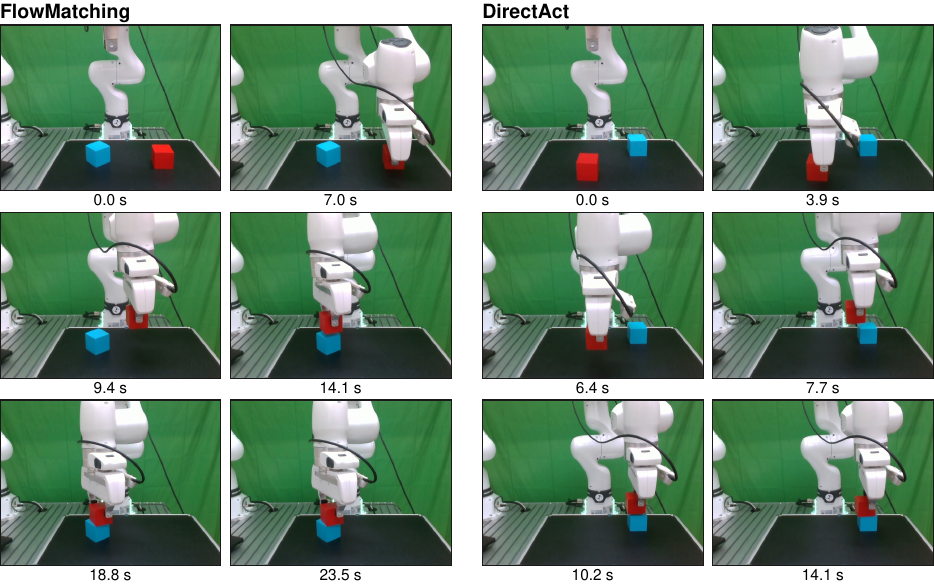}
\captionof{figure}{\textbf{Successful block stacking.}}
\label{fig:franka_stack_success}
\end{minipage}\par
\clearpage
\subsection{Contrasting executions}
\label{app:real_world_comparisons}
\noindent\begin{minipage}{\linewidth}
\centering
\includegraphics[width=.94\linewidth]{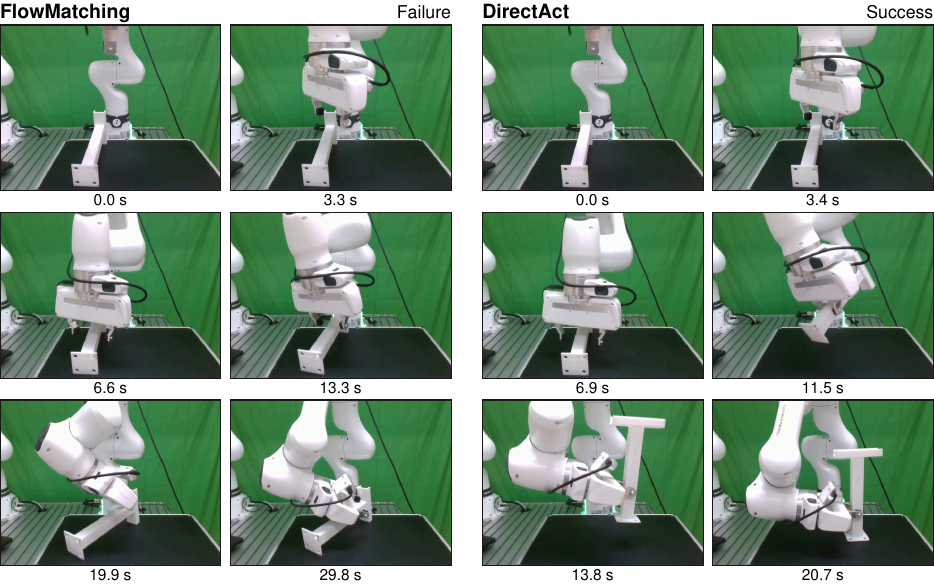}
\captionof{figure}{\textbf{Grasping during bracket flipping.} FlowMatching fails to grasp the bracket and pushes it aside. DirectAct grasps the bracket and turns it upright.}
\label{fig:franka_bracket_comparison}
\end{minipage}\par
\par\vspace{6pt}
\noindent\begin{minipage}{\linewidth}
\centering
\includegraphics[width=.94\linewidth]{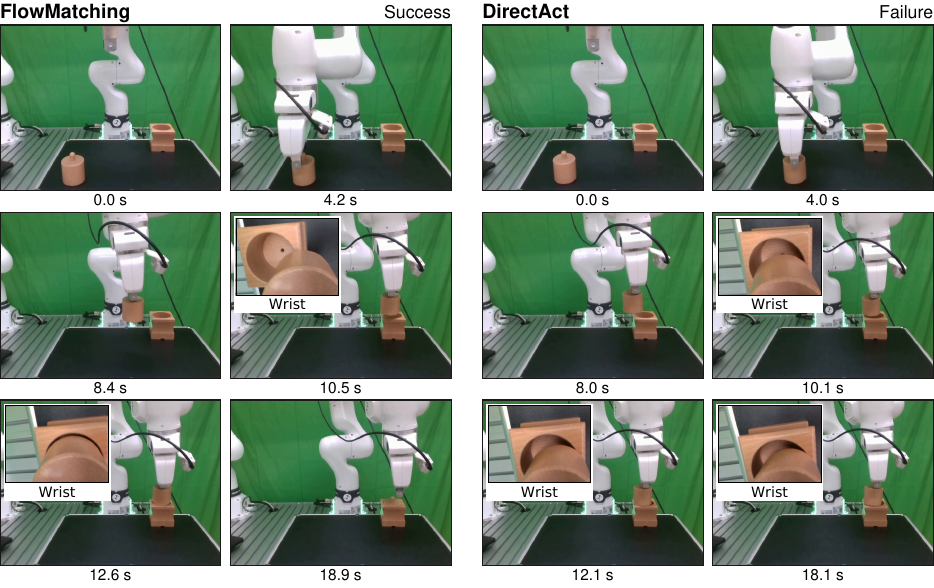}
\captionof{figure}{\textbf{Alignment during cylinder insertion.} FlowMatching inserts the cylinder into the hole. DirectAct holds the cylinder off center and fails to complete the insertion. Insets show synchronized wrist camera views.}
\label{fig:franka_insert_comparison}
\end{minipage}\par